%% file: main.tex
\documentclass[letterpaper,journal]{IEEEtran}
\usepackage{amsmath,amsfonts}
\usepackage{algorithmic}
\usepackage{algorithm}
\usepackage{array}
\usepackage[caption=false,font=normalsize,labelfont=sf,textfont=sf]{subfig}
\usepackage{textcomp}
\usepackage{stfloats}
\usepackage{url}
\usepackage{verbatim}
\usepackage{graphicx}
\usepackage{cite}
\usepackage[colorlinks=true, linkcolor=black, citecolor=black, urlcolor=blue]{hyperref}
\usepackage{booktabs}    
\usepackage{amssymb}     
\usepackage{multirow}
\usepackage{makecell}      
\usepackage{pifont}        
\usepackage{adjustbox}
\usepackage[table]{xcolor}
\usepackage{orcidlink}  
\usepackage[switch]{lineno}

\begin{document}

\title{H-SynerFlow: Learning Synergetic Spatio-Temporal Flows \\ via Hypergraph Structures for Action Quality Assessment}

\author{Shaowu~Yao\,\orcidlink{0009-0000-0369-8254}, 
Qing~Lei\,\orcidlink{0000-0003-3573-4226},~\IEEEmembership{Member,~IEEE},
Hongbo~Zhang\,\orcidlink{0000-0001-5536-5224},~\IEEEmembership{Senior Member,~IEEE},
Jixiang~Du\,\orcidlink{0000-0003-2386-770X},
Jin~Gou\,\orcidlink{},~\IEEEmembership{Senior Member,~IEEE},
and Shangce~Gao\,\orcidlink{0000-0001-5042-3261},~\IEEEmembership{Senior Member,~IEEE}%
\thanks{Corresponding author: Qing Lei.}%

\thanks{Shaowu Yao, Qing Lei and Jin Gou are with the College of Computer Science and Technology, Huaqiao University, Xiamen 361021, China (e-mail: yaozhen625@gmail.com; leiqing@hqu.edu.cn; goujin@hqu.edu.cn).}%
\thanks{Hongbo Zhang and Jixiang Du are with the Fujian Key Laboratory of Big Data Intelligence and Security, Huaqiao University, Xiamen 361021, China (e-mail: zhanghongbo@hqu.edu.cn; jxdu@hqu.edu.cn).}%
\thanks{Shangce Gao is with the Faculty of Engineering, University of Toyama, Toyama-shi 930-8555, Japan (e-mail: gaosc@eng.u-toyama.ac.jp).}

\thanks{Digital Object Identifier: \href{https://doi.org/10.1109/TCSVT.2026.3749931}{10.1109/TCSVT.2026.3749931}}

}
\markboth{IEEE TRANSACTIONS ON CIRCUITS AND SYSTEMS FOR VIDEO TECHNOLOGY, VOL. XX, NO. XX, XX XXXX}%
{Yao \MakeLowercase{\textit{et al.}}: H-SynerFlow: Learning Synergetic Spatio-Temporal Flows via Hypergraph Structures for Action Quality Assessment}

\IEEEpubid{\parbox{\textwidth}{\centering\scriptsize
Copyright \copyright~2026 IEEE. Personal use of this material is permitted. However, permission to use this material\\
for any other purposes must be obtained from the IEEE by sending an email to pubs-permissions@ieee.org.
}}


\maketitle

\input{sec/00-abstract}

\input{sec/01-intro}
\input{sec/02-related}
\input{sec/03-method}
\input{sec/04-exp}
\input{sec/05-conclusion}

\section*{Acknowledgments}
This work was partially supported by the National Natural Science Foundation of China under grant 62001176; the Natural Science Foundation of Fujian Province of China under grant {2026J001761}, 2025J01177, {2025J01179}; the Japan Society for the Promotion of Science (JSPS) KAKENHI under Grants JP25K03179.

\bibliographystyle{IEEEtran}
\bibliography{references}


\begin{IEEEbiography}[{\includegraphics[width=1in,height=1.1in,clip,keepaspectratio]{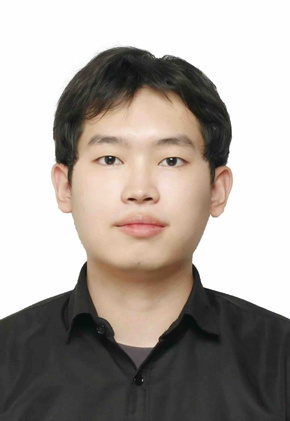}}]{Shaowu Yao} 
received the B.S. degree from the Wuhan Institute of Technology, Wuhan, China. He is currently pursuing the M.S. degree with Huaqiao University, Xiamen, China. His research interests include long-term action quality assessment and video understanding.
\end{IEEEbiography}
\vspace{-3em}
\begin{IEEEbiography}[{\includegraphics[width=1in,height=1.1in,clip,keepaspectratio]{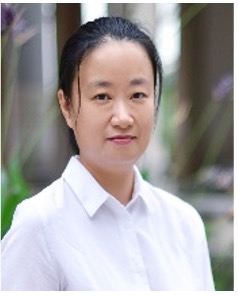}}]{Qing Lei}
(Member, IEEE) received the Ph.D. from the Cognitive Science Department of Xiamen University, China. She is currently an associate professor with the College of Computer Science and Technology, Huaqiao University, China. Her research interests include human motion analysis and action understanding.
\end{IEEEbiography}
\vspace{-3em}
\begin{IEEEbiography}[{\includegraphics[width=1in,height=1.1in,clip,keepaspectratio]{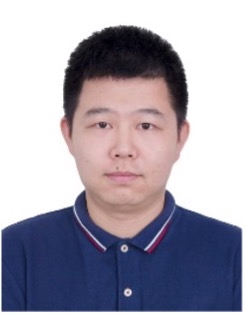}}]{Hongbo Zhang}
(Senior Member, IEEE) received the Ph.D. in Computer Science from Xiamen University in 2013. Currently, he is currently an associate professor with the College of Computer Science and Technology, Huaqiao University, China. His research interests include computer vision and pattern recognition.
\end{IEEEbiography}
\vspace{-3em}
\begin{IEEEbiography}[{\includegraphics[width=1in,height=1.1in,clip,keepaspectratio]{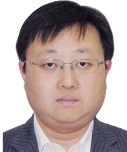}}]{Jixiang Du}
received the Ph.D. in Pattern Recognition and Intelligent System from the University of Science and Technology of China (USTC), Hefei, China in 2005. He is currently a professor with the College of Computer Science and Technology, Huaqiao University, China. He is the director of Fujian Key Laboratory of Big Data Intelligence and Security. His current research interests mainly include pattern recognition and machine learning.
\end{IEEEbiography}
\vspace{-3em}
\begin{IEEEbiography}[{\includegraphics[width=1in,height=1.1in,clip,keepaspectratio]{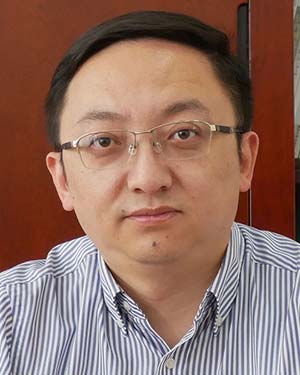}}]{Jin Gou}
(Senior Member, IEEE) received the Ph.D. degree in computer science and technology from Zhejiang University, China, in 2006. He is currently a professor with Huaqiao University, Xiamen, China. His main research interests include knowledge fusion and artificial intelligence.
\end{IEEEbiography}
\vspace{-3em}
\begin{IEEEbiography}[{\includegraphics[width=1in,height=1.1in,clip,keepaspectratio]{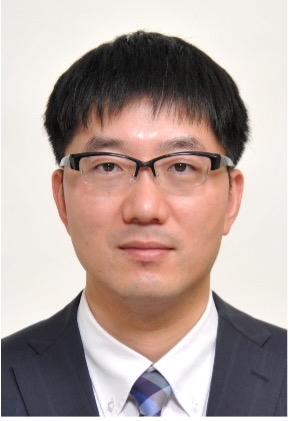}}]{Shangce Gao}
(Senior Member, IEEE) received his Ph.D. degree in Innovative Life Science from the University of Toyama, Toyama, Japan, in 2011. He is currently a Professor with the Faculty of Engineering at the University of Toyama. His research interests focus on brain-inspired neural networks and their applications in medical diagnosis and drug discovery. He serves as an Associate Editor for several international journals, including IEEE Transactions on Neural Networks and Learning Systems and the IEEE/CAA Journal of Automatica Sinica.
\end{IEEEbiography}


\vfill

\end{document}

%% file: sec/00-abstract.tex
\begin{abstract}
Long-term action quality assessment (AQA) evaluates the performance of long-term actions that occur in a video. Existing methods typically rely on global temporal modeling or decoupled spatio-temporal processing. However, global modeling approaches often suffer from over-smoothing of fine-grained quality-critical cues, while decoupled methods disrupt the intrinsic spatio-temporal consistency that is essential for capturing coordination dynamics. This work argues that local fine-grained spatio-temporal consistency representation is more effective than global temporal modeling for action quality assessment, since decisive quality cues often manifest in subtle, transient coordination patterns rather than holistic semantics. To this end, we propose H-SynerFlow, a unified spatio-temporal hypergraph framework that explicitly models high-order dependencies across frames and joints within a local observation window. Specifically, the Synergetic Hypergraph Stream (SHS) constructs multi-granularity hyperedges---fine-grained for capturing local rhythmic variations, and coarse-grained for stable execution patterns---to enforce joint-time consistency via semantics-driven rules. Then, a Semantic-Aligned Multi-Kernel Hypergraph Operator (SA-MKHO) mitigates the semantic gap between recognition-based features and the quality assessment target, while the Quality Perceptive Module (QPM) projects these aligned features onto a set of learnable scoring elements that indicate key quality factors. {Extensive experiments on RG and Fis-V validate H-SynerFlow, and experiments on FS1000 further demonstrate the effectiveness of SHS. In particular, H-SynerFlow achieves a Spearman's correlation of 0.870 on RG, representing a 7.4\% improvement over the previous best result of 0.810. Code is available at \url{https://github.com/zzhenyao/H-SynerFlow}.}
\end{abstract}

\begin{IEEEkeywords}
Action quality assessment, long-term video understanding, spatio-temporal hypergraph, sports performance analysis.
\end{IEEEkeywords}

%% file: sec/01-intro.tex
\section{Introduction}

\IEEEPARstart{A}{ction} Quality Assessment (AQA) aims to predict the execution quality of human actions from video or skeletal sequences. Unlike action classification, which identifies categories, AQA demands fine-grained evaluation of performance---spanning fluidity, limb coordination, and structural stability~\cite{Xu-HumanCentricFineGrainedAction-2025,Liu-AdaptiveSpatiotemporalGraph-2025,Qi-ActionQualityAssessment-2025,Lei-SkeletalSpatiotemporalDecoupling-2025, Xu-LanguageGuidedAudioVisualLearning-2025}. As the demand for automated assessment in sports analytics, rehabilitation monitoring, and skill assessment increases, classification task may not full capturing and interpreting the nuances of human movements to accommodate these application fields~\cite{Xu-HumanCentricFineGrainedAction-2025,Zhou-PHIBridgingDomain-2025}. Consequently, accurate quantification of action quality through spatio-temporal structure and semantic understanding has emerged as a central challenge in intelligent video analysis.

\IEEEpubidadjcol
Existing AQA research can be broadly categorized into three paradigms: appearance dynamics modeling using RGB videos, structured representation via skeleton sequences~\cite{Dong-LucidActionHierarchicalMultimodel-2024,Lei-SkeletalSpatiotemporalDecoupling-2025,Nekoui-EAGLEEyeExtremeposeAction-2021}, and hybrid multi-modal fusion~\cite{Xu-QualityGuidedVisionLanguageLearning-2025,Wang-BeatsScoresMultiModal-2025,Qi-ActionQualityAssessment-2025}. Among them, skeleton-based AQA is appealing due to its compact structure and robustness to appearance variations, yet it still struggles to capture fine-grained quality cues in long sequences. {A counterintuitive observation, termed \emph{Performance Inversion}, is that skeletal methods often outperform RGB-based methods in action recognition yet tend to lag behind strong RGB baselines in long-sequence AQA.} On the Fis-V dataset~\cite{Xu-LearningScoreFigure-2020}, SSTDT~\cite{Lei-SkeletalSpatiotemporalDecoupling-2025} achieves a Spearman’s rank correlation coefficient (SRCC) of $0.698$, lagging behind the RGB method of PHI~\cite{Zhou-PHIBridgingDomain-2025}. Through further analysis, we attribute this phenomenon to a fundamental limitation of existing skeleton-based AQA methods: they lack explicit modeling of fine-grained \emph{spatio-temporal consistency}. In particular, global temporal aggregation may smooth out transient but score-critical coordination details, while decoupled spatio-temporal graph convolution pipelines (e.g. ST-GCN~\cite{Yan-SpatialTemporalGraph-2018})  break cross-frame, cross-joint coupling, making it difficult to capture higher-order dependencies among joint trajectories over time.

\begin{figure}[!t]
\centering
\includegraphics[]{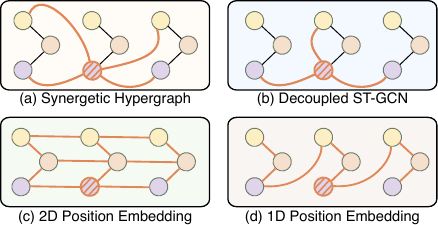}
\caption{Comparison of spatio-temporal modeling mechanisms. (a) Synergetic Hypergraph: models dependencies across frames and joints jointly within local windows. (b) Decoupled ST-GCN: separates spatial (intra-frame) and temporal (inter-frame) operations, weakening spatio-temporal coupling. (c) Transformer with 2D positional encoding: captures frame-joint interactions in a global manner. (d) Transformer with 1D temporal encoding: applies temporal encoding only and ignores explicit spatial structure. These global methods typically do not explicitly enforce local spatio-temporal constraints.}
\label{fig_first}
\end{figure}

In long-sequence AQA, existing methods typically follow a \textit{segment-as-frame} paradigm, yet this approach faces fundamental limitations in both global and decoupled designs. Firstly, global temporal modeling faces an inherent dilemma between receptive field expansion and detail preservation. While the evolution from LSTMs~\cite{Xu-LearningScoreFigure-2020} to Transformer-based models~\cite{Zhang-LOGOLongFormVideo-2023} or Mamba structures~\cite{Wang-LearningLongRangeAction-2025} successfully captures long-range dependencies, and recent multi-modal approaches align semantic contexts~\cite{Du-LearningSemanticsGuidedRepresentations-2024}, the resulting aggregation often compresses the sequence into abstract representations. This process inevitably leads to the ``over-smoothing'' of fine-grained dynamics. {However, in quality assessment, decisive cues are often embedded in subtle deviations, such as transient joint jitter or rhythmic misalignment. Such cues are easily obliterated when global models sacrifice low-level features for high-level context.}

Secondly, decoupled spatio-temporal modeling disrupts intrinsic joint-time constraints, thereby severing the interaction paths required for physical coordination. Mainstream skeleton representation networks, such as ST-GCNs, as shown in Fig.~\ref{fig_first}(b), adopt a ``space-time split'' strategy~\cite{Pan-ActionAssessmentJoint-2019, Yu-EGCNEnsemblebasedLearning-2022} that intra-frame topology is processed by graph convolution, while inter-frame dynamics are handled by 1D temporal convolution. Although computationally efficient, this isolation cuts off high-order interaction paths across distinct frames and joints, making it difficult to model coordination chains (e.g., how an arm swing at take-off explicitly determines knee cushioning at landing). In contrast, alternative Transformer schemes either flatten the spatial structure as shown in Fig.~\ref{fig_first}(d) or apply global attention that neglects local constraints as shown in Fig.~\ref{fig_first}(c). Crucially, action quality, unlike action recognition which relies on global semantics, is determined by its \textit{local-window sensitivity} to specific critical phases (e.g., the entry phase in diving or landing in figure skating). {Within these windows, spatio-temporal consistency is important, as reflected in limb compactness and precise synchronization.} Current designs, by decoupling space and time or over-globalizing features, fail to explicitly enforce these decisive local constraints.

To overcome these limitations, we propose H-SynerFlow, a unified spatio-temporal hypergraph framework designed to capture high-order dependencies across frames and joints, as illustrated in Fig.~\ref{fig_first}(a). While hypergraphs have been explored in action recognition~\cite{Feng-HypergraphNeuralNetworks-2019}, existing methods remain confined to the spatial domain. For instance, Zhou et al.~\cite{Zhou-AdaptiveHyperGraphConvolution-2025} and Zhu et al.~\cite{Zhu-SelectiveHypergraphConvolutional-2022} utilize hypergraphs primarily to model non-physical spatial connections within frames, yet they overlook explicit joint-time dynamics. Such approaches still fall short of unifying space and time, failing to capture the fine-grained local variations (e.g., transient coordination) that are critical for AQA. Unlike decoupled graphs or globally-attentive token mixers, our approach constructs spatio-temporal hyperedges that explicitly connect multiple joints across adjacent frames within local windows. This design provides a structured mechanism to enforce joint-time consistency, enabling the model to capture the high-order coordination cues critical for precise quality assessment.

To achieve this unified modeling, H-SynerFlow is built upon three core components that systematically restore spatio-temporal unity. Firstly, the Synergetic Hypergraph Stream (SHS) constructs multi-granular hypergraphs via semantics-driven rules to explicitly model local joint-time consistency. By stacking hypergraph blocks with temporal downsampling, SHS progressively expands the receptive field while encoding structural priors, thereby resolving the conflict between long-range dependency and local fine-grained details. Secondly, the Semantic-Aligned Multi-Kernel Hypergraph Operator (SA-MKHO) employs learnable multi-kernel weights to perform differentiated aggregation within hyperedges. This mechanism effectively aligns recognition-oriented features with quality-specific semantics while preserving structural stability. Finally, mimicking the decision logic of human judges, the Quality Perceptive Module (QPM) maps structured joint features from low-level streams onto learnable quality scoring elements. Through learnable scoring targets and attention-based pooling, QPM abstracts scoring semantics from both global coordination and local technical details, enabling precise inference of the final quality score.

{Extensive experiments on RG~\cite{Zeng-HybridDynamicstaticContextaware-2020} and Fis-V~\cite{Xu-LearningScoreFigure-2020} demonstrate the effectiveness of H-SynerFlow. Meanwhile, experiments on FS1000~\cite{Xia-SkatingMixerLongTermSport-2023} further show that SHS can effectively model local spatio-temporal consistency across different AQA methods and modality settings.} The main contributions are summarized as follows:
\begin{itemize}
\item \textbf{Unified Spatio-Temporal Hypergraph Framework.} H-SynerFlow overcomes the limitations of decoupled modeling by integrating local fine-grained consistency with long-range receptive fields via a hierarchical hypergraph stream.
\item \textbf{Bridging the Semantic Gap.} A Semantic-Aligned Multi-Kernel Hypergraph Operator enables role-sensitive aggregation, effectively aligning generic recognition representations with quality-specific semantics.
\item \textbf{Quality Perceptive Representation.} The proposed Quality Perceptive Module leverages learnable prototypes to abstract scoring semantics from structured features, jointly capturing global coordination and local technical cues.
\item \textbf{Superior Performance and Robustness.} {Extensive experiments demonstrate the performance advantages of H-SynerFlow and its robustness to occlusion, and further validate the effectiveness of skeleton spatio-temporal consistency modeling in broader AQA settings.}
\end{itemize}

The remainder of this paper is organized as follows. Section II reviews related work on action quality assessment and hypergraph methods. Section III presents the H-SynerFlow framework. Section IV describes experiments and analysis. Section V concludes the paper.

%% file: sec/02-related.tex
\begin{figure*}[!t]
\centering
\includegraphics[width=\textwidth]{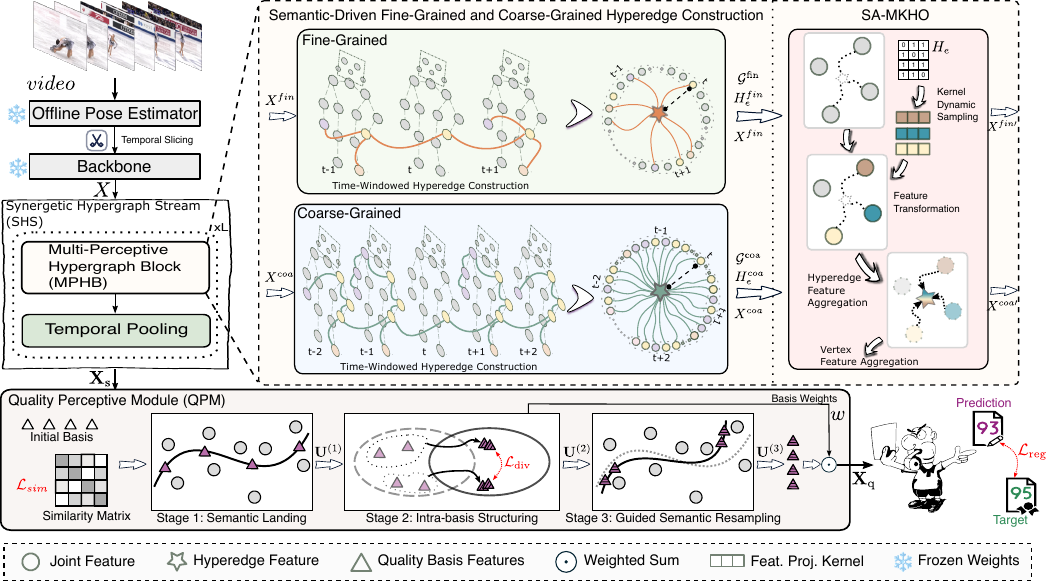}
\caption{{Overview of H-SynerFlow. The Synergetic Hypergraph Stream (SHS) captures local spatio-temporal consistency through fine-grained and coarse-grained hyperedge construction with Semantic-Aligned Multi-Kernel Hypergraph operator (SA-MKHO). The Quality Perceptive Module (QPM) projects the refined features onto quality-aware semantic bases for score prediction.}}
\label{fig_main}
\end{figure*}

\section{RELATED WORK}

This section reviews the mainstream modeling paradigms in the AQA task, focusing on the evolution of temporal and skeletal modeling, and discussing the current application status of hypergraph learning.

\subsection{Spatio-Temporal Modeling in AQA}

The central research problem in AQA is how to extract features from long videos that accurately reflect action quality~\cite{Yun-SemisupervisedTeacher-2024, Dadashzadeh-PECoPParameterEfficient-2024, Li-ContinualActionAssessment-2024, Zhou-MAGRManifoldAlignedGraph-2024,Majeedi-RICA2RubricInformedCalibrated-2024,Zhang-SemiSupervisedActionQuality-2022,Jain-ActionQualityAssessment-2021}. In terms of temporal modeling, the technical route has evolved from Recurrent Neural Networks (RNNs) to the Transformer architecture. Early works widely adopted LSTM~\cite{Hochreiter-LSTM-1997} and its variants~\cite{Xu-LearningScoreFigure-2020} to handle variable-length video sequences. Beyond recurrent modeling, early attempts also explored context-aware or hierarchical aggregation to balance segment-level semantics and local details in long sequences~\cite{Zeng-HybridDynamicstaticContextaware-2020, Gao-AsymmetricModelingAction-2020, Zhou-HierarchicalGraphConvolutional-2023,Luo-RhythmerRankingBasedSkill-2025}. With the rise of the self-attention mechanism, the Transformer~\cite{Vaswani-Transformer-2017, Zhang-LOGOLongFormVideo-2023} and Mamba~\cite{Albert-Mamba-2024, Wang-LearningLongRangeAction-2025} have become dominant due to their powerful long-range dependency capture capabilities. In particular, efficiency-oriented long-sequence designs (e.g., memory-style recurrence or state-space modeling) further improve scalability for long-form sports routines~\cite{Xia-SkatingMixerLongTermSport-2023, Wang-LearningLongRangeAction-2025}. Furthermore, to compensate for the limitations of pure visual information, multi-modal methods have emerged{~\cite{Ding-2MAFStrongMultiModality-2024}}, enhancing feature semantic alignment by integrating audio beats~\cite{Wang-BeatsScoresMultiModal-2025}, textual descriptions~\cite{Du-LearningSemanticsGuidedRepresentations-2024}, or expert knowledge{~\cite{Zhou-PHIBridgingDomain-2025,Xu-VisionLanguageActionKnowledge-2024}}. From the perspective of temporal granularity, existing methods largely rely on global aggregation for long-range context~\cite{Xu-FineParserFineGrainedSpatioTemporal-2024, Bai-ActionQualityAssessment-2022}, while recent studies increasingly emphasize local-window or stage-aware modeling (e.g., key phases and sparse informative segments) to preserve quality-critical details~\cite{Ji-LocalizationassistedUncertaintyScore-2023, Zhang-AdaptiveStageAwareAssessment-2024, Zahan-LearningSparseTemporal-2024}. Nevertheless, explicit modeling of local spatio-temporal consistency within spatio-temporal neighborhoods remains insufficient in most long-sequence AQA pipelines.

Regarding skeletal modeling, Graph Convolutional Networks (GCNs)~\cite{Shi-TwoStreamAdaptiveGraph-2019,Chi-InfoGCNRepresentationLearning-2022,Xie-DynamicSemanticBasedSpatialTemporal-2024} serve as the primary tool for structured representation. Since the introduction of ST-GCN into AQA~\cite{Pan-ActionAssessmentJoint-2019}, research has focused on feature decoupling and enhancement. For example, some works refined action representation by decoupling bone and joint graphs~\cite{Chen-SportsCapMonocular3D-2021}, introducing orientation features~\cite{Yu-EGCNEnsemblebasedLearning-2022}, or utilizing contrastive learning~\cite{Yao-ContrastiveLearningNetwork-2023}. To address the challenges of long sequences, hierarchical designs~\cite{Qi-ActionQualityAssessment-2025, Lei-MultiskeletonStructuresGraph-2023} have been employed to mitigate the decay of temporal information, and recent decoupled spatio-temporal transformer designs further enhance long-range modeling efficiency~\cite{Lei-SkeletalSpatiotemporalDecoupling-2025}. However, as discussed in the Introduction, most of these methods are limited to decoupled spatio-temporal processing, making it difficult to capture high-order joint synergy.

\subsection{Hypergraph Learning}

Hypergraphs are a powerful tool for modeling high-order complex dependencies, owing to their property of using a hyperedge to connect an arbitrary number of nodes. Fundamentally, the Hypergraph Neural Network (HGNN) proposed by Feng et al.~\cite{Feng-HypergraphNeuralNetworks-2019} and its subsequent variants~\cite{Gao-HGNNGeneralHypergraph-2023} established the basis for hypergraph convolution. In action analysis, hypergraphs have been successfully applied to capture limb group interactions~\cite{Gao-HypergraphBasedMultiViewAction-2024} or semantic part associations~\cite{Feng-HyperYOLOWhenVisual-2025}. However, existing applications are mostly confined to action recognition tasks~\cite{Zhou-AdaptiveHyperGraphConvolution-2025,Zhu-SelectiveHypergraphConvolutional-2022} and primarily focus on the static construction of hyperedges in the spatial dimension. {In AQA, constructing a spatio-temporal hypergraph that jointly spans the temporal and spatial dimensions to explicitly constrain dynamic consistency during action execution remains underexplored.} This is the main point of departure for the H-SynerFlow framework proposed in this paper.

%% file: sec/03-method.tex
\section{METHODOLOGY: H-SynerFlow}

We propose H-SynerFlow (H-SynF), a unified framework designed to capture local fine-grained spatio-temporal consistency for Action Quality Assessment (AQA). As illustrated in Fig.~\ref{fig_main}, the framework transforms generic skeletal features into quality-aware representations through hypergraph-based spatio-temporal modeling and perceptive quality space projection.

\subsection{Overview}

Given an input video, we first extract joint features $\mathbf{X} \in \mathbb{R}^{T \times J \times C}$ using a backbone, where $T$, $J$, and $C$ denote the number of temporal segments (treated as frames), joints, and feature channels, respectively. Unlike recognition tasks that focus on class separability, AQA requires modeling subtle execution variations. To achieve this, $\mathbf{X}$ is fed into the Synergetic Hypergraph Stream (SHS). By modeling the sequence as a spatio-temporal hypergraph, SHS explicitly captures high-order dependencies across frames and joints, rectifying the features from a classification-biased space to a structure-sensitive space $\mathbf{X}_{\mathrm{s}}$. Subsequently, to bridge the gap between low-level kinematics and high-level assessment criteria, the Quality Perceptive Module (QPM) projects $\mathbf{X}_{\mathrm{s}}$ onto a set of learnable semantic bases. This process abstracts critical quality factors (e.g., stability, rhythm) into a compact descriptor $\mathbf{X}_{\mathrm{q}}$. Finally, a regression head predicts the quality score $\hat{y}$. The network is trained end-to-end with a regression loss:
\begin{equation}
\mathcal{L}_{\mathrm{reg}} = \left\lVert \hat{y} - y \right\rVert_2^2
\end{equation}
where $y$ is the ground-truth score. 
We also use a quality aggregation loss 
\(
\mathcal{L}_{\mathrm{QPM}} = \mathcal{L}_{\mathrm{sim}} + \mathcal{L}_{\mathrm{div}}
\),
where $\mathcal{L}_{\mathrm{sim}}$ is defined in Eq.~(\ref{eq:sim_loss}) 
and $\mathcal{L}_{\mathrm{div}}$ is defined in Eq.~(\ref{eq:div_loss}), 
to ensure diversity of the learned semantic bases.
The total training loss is defined as:
\begin{equation}
\mathcal{L}_{\mathrm{total}} = \mathcal{L}_{\mathrm{reg}} + \lambda \mathcal{L}_{\mathrm{QPM}}
\end{equation}
where the scaling factor $\lambda = \min(1, \alpha \mathcal{L}_{\mathrm{reg}} / (\mathcal{L}_{\mathrm{QPM}}+\varepsilon))$ is dynamically computed (gradient detached) with $\alpha=0.1$ and a small constant $\varepsilon$ for numerical stability.

\subsection{Semantic-Driven Hyperedge Construction}

Action quality relies on high-order semantics, such as rhythm and coordination, which emerge from complex interactions across both space and time. Existing approaches often decouple spatial topology and temporal evolution, severing these critical dependencies and limiting the representation of multi-joint synergy. To address this, we construct a hypergraph in a unified spatio-temporal space, explicitly modeling high-order correlations to capture both local details and global consistency.

Our design employs multi-granularity hyperedges to enforce constraints at different scales. We define short-term hyperedges within a narrow temporal window (e.g., 3 frames) with sparse connections to detect local fine-grained perturbations and subtle rhythmic changes. Complementarily, long-term hyperedges span a wider range (e.g., 5 frames) with denser connections to model stable execution patterns and global trends. This dual-scale mechanism ensures the model captures transient variations while maintaining awareness of the overall action progression.

\subsubsection{Semantic Joint Grouping and Hyperedge Semantics}

\begin{figure}[!t]
\centering
\includegraphics[width=\linewidth]{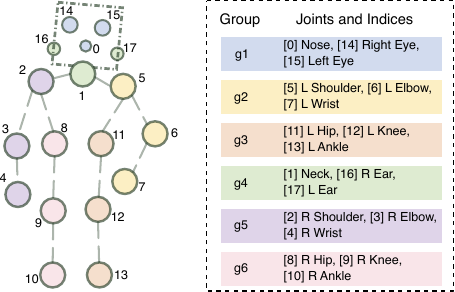}
\caption{Body joint grouping strategy. Joints are partitioned into six functional groups (g1-g6) based on kinematic roles.}
\label{fig_joint}
\end{figure}

To capture biomechanical synergy beyond static skeletal topology, we propose a Semantic Joint Grouping mechanism. We partition the 18 COCO keypoints into six functional regions  (Fig.~\ref{fig_joint}): left/right upper limbs, left/right lower limbs, head, and neck. This enables the model to reason about functional collaboration (e.g., stability, coordination), which is crucial for AQA but often missed by geometry-based graph constructions.

Based on this partition, for each node \(v_{t,j}\) at timestep \(t\) belonging to a functional group \(g_k\), {where \(k\in\{1,\ldots,6\}\),} we define three semantic relation groups. Unlike distance-based neighborhoods, our relations are driven by human functional priors:
\begin{itemize}
    \item Temporal Self Group: Enforces local posture consistency by connecting nodes within the same functional region. The set of all nodes in this group is denoted as \(G_{t,*}^{\mathrm{self}} = g_k\).
    
    \item Symmetric Group: Models bilateral coordination for balance assessment by connecting to the symmetrically opposed functional region. This group is defined as {\(G_{t,*}^{\mathrm{sym}}=g_{((k+2)\bmod 6)+1}\)}.
    
    \item Cross-Group Generalization: Establishes information propagation paths between adjacent body parts. This relation is defined as {\(G_{t,*}^{\mathrm{gen}}=g_{(k\bmod 6)+1}\)}.
\end{itemize}

Here, the subscript \(*\) denotes the entire set of nodes within the target functional group at timestep \(t\). {The subscript \(j\) (e.g., \(G_{t,j}^{\mathrm{sym}}\)) denotes a singleton set containing its corresponding node. We first identify the position of joint \(j\) in its group \(g_k\), and then select the joint at the same intra-group position in the target group to establish a one-to-one correspondence.} This multi-relation design ensures that after multiple hypergraph convolutions, each node's receptive field can functionally span the entire body, allowing the model to build a holistic representation from local consistency to global synergy.

\subsubsection{Semantic-Driven Fine- and Coarse-Grained Hyperedge Construction}

{Based on the semantic grouping, we construct Fine-grained ($\mathcal{G}^{\mathrm{fin}}$) and Coarse-grained ($\mathcal{G}^{\mathrm{coa}}$) hypergraphs to capture action dynamics across different temporal scales.} Unlike previous approaches that limit hyperedges to intra-frame spatial connections~\cite{Zhou-AdaptiveHyperGraphConvolution-2025, Zhu-SelectiveHypergraphConvolutional-2022}, our design explicitly constructs cross-frame and cross-joint hyperedges. This structure ensures the strict spatio-temporal consistency required for AQA tasks.

\paragraph{Fine-Grained Hyperedge Construction}
The fine-grained hypergraph models continuous dynamic changes within a short range. For a center frame $t$, we employ a symmetric 3-frame window ($t-1$ to $t+1$). We select representative nodes from the previous and subsequent frames across all three semantic relations. Specifically, for a node $v_{t,j}$, the fine-grained neighborhood is defined as:
\begin{equation}
\mathcal{N}^{\mathrm{fin}}_{t,j} = \bigcup_{s \in \{-1, 1\}} \left( G_{t+s,j}^{\mathrm{self}} \cup G_{t+s,j}^{\mathrm{sym}} \cup G_{t+s,j}^{\mathrm{gen}} \right)
\label{eq:fine_neighborhood}
\end{equation}
and the corresponding hyperedge is $e_{t,j}^{\mathrm{fin}} = \{ v_{t,j} \} \cup \mathcal{N}^{\mathrm{fin}}_{t,j}$. This sparse connection strategy focuses on high-frequency variations and instantaneous cross-part coordination.

\paragraph{Coarse-Grained Hyperedge Construction}
The coarse-grained hypergraph spans a 5-frame window ($t-2$ to $t+2$) to model stable execution patterns. To balance receptive field expansion with noise suppression, we adopt a temporal distance-aware connection strategy: density decreases as temporal distance increases.

For near neighbors ($t\pm 1$), we use full-group connections for the Self and Symmetric relations to ensure structural integrity:
\begin{equation}
\mathcal{N}^{\mathrm{coa_1}}_{t,j} = \bigcup_{s \in \{-1, 1\}} \left( G_{t+s,*}^{\mathrm{self}} \cup G_{t+s,*}^{\mathrm{sym}} \cup G_{t+s,j}^{\mathrm{gen}} \right)
\label{eq:coarse_near}
\end{equation}

For distant neighbors ($t\pm 2$), we maintain full-group connections only for the Self relation, while degrading others to single representative nodes to mitigate interference from distant frames:
\begin{equation}
\mathcal{N}^{\mathrm{coa_2}}_{t,j} = \bigcup_{s \in \{-2, 2\}} \left( G_{t+s,*}^{\mathrm{self}} \cup G_{t+s,j}^{\mathrm{sym}} \cup G_{t+s,j}^{\mathrm{gen}} \right)
\label{eq:coarse_far}
\end{equation}

Finally, the coarse-grained hyperedge is defined as $e_{t,j}^{\mathrm{coa}} = \{ v_{t,j} \} \cup \mathcal{N}^{\mathrm{coa_1}}_{t,j} \cup \mathcal{N}^{\mathrm{coa_2}}_{t,j}$. {This design follows the principle of temporal locality by gradually reducing connection density as temporal distance increases, thereby robustly modeling long-term dependencies while effectively filtering noise.}

\subsection{Long-Sequence Hypergraph and Semantic Aligned Multi-Kernel Hypergraph Operator (SA-MKHO)}

\subsubsection{Long-Sequence Hypergraph Construction}

Given the input sequence \(X \in \mathbb{R}^{T \times J \times C}\), we first apply symmetric padding to extend the temporal dimension to \(T' = T + 2\mathrm{pad}\), where \(\mathrm{pad} = \lfloor (w-1)/2 \rfloor\) depends on the window size \(w\) (e.g., \(w=3\) for fine-grained, \(w=5\) for coarse-grained). We then flatten the sequence into a 1D node representation \(X_{\mathrm{hg}} \in \mathbb{R}^{N \times C}\) with \(N = T' \cdot J\). A bijection \(p = f_{\mathrm{node}}(t,j) = t \cdot J + j\) maps the spatio-temporal coordinates \((t,j)\) to the node index \(p\), facilitating unified hypergraph operations.

We define the spatio-temporal hypergraph \(\mathcal{G} = (\mathcal{V}, \mathcal{E}, W^{\mathrm{mp}})\) over the padded domain. The node set covers the entire sequence, while the hyperedge set corresponds to valid center nodes in the non-padded region:
\(
\mathcal{V} = \{ v_{t,j} \mid 0 \le t < T',\, 0 \le j < J \}, \quad
\mathcal{E} = \{ e_{t,j} \mid \mathrm{pad} \le t < T' - \mathrm{pad},\, 0 \le j < J \}.
\)
Here, the {nodes connected by} each hyperedge \(e_{t,j}\) are determined by the fine-grained \(\mathcal{N}^{\mathrm{fin}}_{t,j}\) or coarse-grained neighborhoods defined previously.

To formalize the topology, we introduce the vertex-hyperedge incidence matrix \(H\), where \(H(v, e) = 1\) if \(v \in e\) and 0 otherwise. In implementation, rows of \(H\) are indexed by hyperedges \(q = f_{\mathrm{edge}}(t,j)\) (valid timesteps only) and columns by nodes \(p\) (all timesteps). We define the vertex-to-hyperedge mapping matrix as \(H_e = H \in \mathbb{R}^{N_e \times N}\), which encodes the inclusion of all nodes (including padded context) into the valid hyperedges.

For the reverse mapping (hyperedge-to-vertex), we consider only the valid nodes that contribute to the final representation:
\(
\mathcal{V}^{\mathrm{valid}} = \{ v_{t,j} \mid \mathrm{pad} \le t < T' - \mathrm{pad},\, 0 \le j < J \},
\)
with cardinality \(N_{\mathrm{valid}} = (T' - 2\mathrm{pad}) \cdot J\). The aggregation matrix \(H_v\) is constructed by selecting columns of \(H_e\) corresponding to \(\mathcal{V}^{\mathrm{valid}}\) and transposing:
\(
H_v = (H_e^{\mathrm{valid}})^\top \in \mathbb{R}^{N_{\mathrm{valid}} \times N_e}.
\)
This ensures that features aggregated from hyperedges are mapped back solely to the non-padded, valid spatio-temporal locations.

Finally, for convolution, we employ shared multi-kernel weights \(W^{\mathrm{mp}} \in \mathbb{R}^{K \times C_{\mathrm{in}} \times C_{\mathrm{out}}}\), where \(K\) is the kernel size. Each hyperedge \(e_{t,j}\) connects \(K\) spatially and temporally aligned neighbors relative to its center \(v_{t,j}\). By enforcing symmetric window construction, we ensure that the kernel center remains structurally aligned across all hyperedges, preventing convolution offsets and enabling consistent local high-order feature extraction.

\subsubsection{Semantic Aligned Multi-Kernel Hypergraph Operator (SA-MKHO)}

Pre-trained features from action recognition models often suffer from a semantic gap, focusing on class separability rather than the quality-specific semantics required for AQA~\cite{Zhou-PHIBridgingDomain-2025}. To bridge this gap, we propose SA-MKHO, which employs distinct kernels for different semantic roles within a hyperedge. This role-sensitive aggregation mechanism explicitly aligns generic recognition representations with quality-aware features that capture rhythm, coordination, and execution consistency.

\paragraph{Multi-Kernel Perceptive v2e Phase - Sliding Window Aggregation}
In standard HGNN frameworks~\cite{Gao-HGNNGeneralHypergraph-2023}, multi-kernel aggregation on global incidence matrices is computationally expensive for long sequences. To address this, we leverage the temporal translation invariance of our hypergraph structure and introduce a sliding window scheme that enables efficient multi-kernel computation while remaining compatible with existing HGNN operations.

For each center timestep \(t\), we define a local temporal window \([t_{\mathrm{start}}, t_{\mathrm{end}}]\) with \(t_{\mathrm{start}} = t - \mathrm{pad}\) and \(t_{\mathrm{end}} = t + \mathrm{pad}\).

The corresponding subset of node features is extracted as:
\begin{equation}
X_{\mathrm{sub}}^{t} = X_{\mathrm{hg}}[t_{\mathrm{start}}\cdot J : (t_{\mathrm{end}}+1)\cdot J, :]
\in \mathbb{R}^{N_{\mathrm{sub}} \times C_{\mathrm{in}}}
\label{eq:xsub}
\end{equation}
where \(N_{\mathrm{sub}} = w \cdot J\). This step reorganizes the long sequence into localized blocks.

Crucially, since the topological rules are consistent across time, we extract a shared structural template \(H_{e}^{(\mathrm{sub})}\) from the global incidence matrix:
\begin{equation}
H_{e}^{(\mathrm{sub})} \in \{0,1\}^{N_e^{(\mathrm{sub})} \times N_{\mathrm{sub}}}
\label{eq:He_sub}
\end{equation}

This template encodes the hyperedge connectivity within a single window and is reused across all timesteps, enabling multi-kernel aggregation via matrix multiplication:
\begin{equation}
E_{sub}^{t} = H_{e}^{(\mathrm{sub})} X_{\mathrm{sub}}^{t} W_{de}^{\mathrm{mp}} ,
\quad
E_{sub}^{t}\in \mathbb{R}^{N_e^{(\mathrm{sub})} \times C_{\mathrm{out}}}
\label{eq:v2e_sub}
\end{equation}
where \(W_{de}^{\mathrm{mp}}\) denotes the kernels dynamically indexed from \(W^{\mathrm{mp}} \in \mathbb{R}^{K \times C_{\mathrm{in}} \times C_{\mathrm{out}}}\) according to node roles in \(H_{e}^{(\mathrm{sub})}\). Finally, the local outputs are concatenated to form the global hyperedge representation:

\begin{equation}
E = \mathrm{concat}_{t} (E_{sub}^{t}) \in \mathbb{R}^{N_e \times C_{\mathrm{out}}}
\label{eq:E_concat}
\end{equation}

This template reuse strategy enables efficient parallelization of multi-kernel aggregation across timesteps, trading modest memory overhead for substantial computational speedup.

\begin{figure}[!t]
\centering
\includegraphics[width=\linewidth]{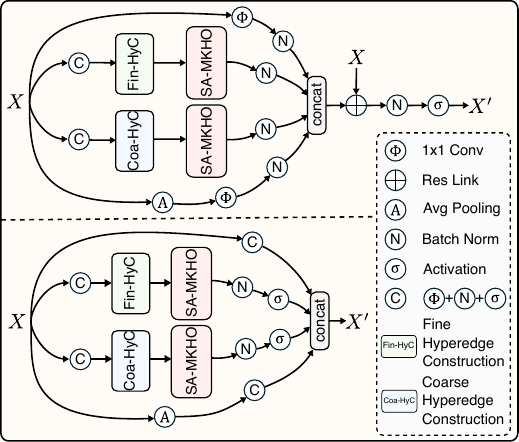}
\caption{Two configurations of the Multi-Perceptive Hypergraph Block (MPHB). Top: residual variant with skip connection. Bottom: direct variant without residual connection.
}
\label{fig_mphb}
\end{figure}

\paragraph{e2v Phase - Center Node Mapping}
The final step maps the aggregated semantics back to the vertex domain. Since each hyperedge corresponds uniquely to a center node, we utilize the valid-node aggregation matrix \(H_v = (H_e^{\mathrm{valid}})^\top\) derived previously:
\begin{equation}
X_{\mathrm{out}} = H_v E , \quad X_{\mathrm{out}} \in \mathbb{R}^{N_{\mathrm{valid}} \times C_{\mathrm{out}}}
\label{eq:e2v}
\end{equation}

Combining these steps, SA-MKHO, denoted as \(\mathcal{S}(\cdot)\), effectively transforms classification-biased features into a quality-sensitive semantic space through structure-aware local modeling.

\subsection{Synergetic Hypergraph Stream (SHS)}

The Synergetic Hypergraph Stream (SHS) addresses the challenge of capturing both local fine-grained consistency and long-range dependencies. It hierarchically stacks Multi-Perceptive Hypergraph Blocks (MPHB) to extract complementary spatio-temporal semantics at multiple scales, inspired by the Inception-style multi-branch design in Szegedy et al.~\cite{Szegedy-GoingDeeperConvolutions-2015}.

\subsubsection{Multi-Perceptive Hypergraph Block (MPHB)}

As illustrated in Fig.~\ref{fig_mphb}, the MPHB transforms input features $\mathbf{X}$ into enhanced representations $\mathbf{X}'$ via four parallel branches{, including} two structural modeling branches {(fine-grained and coarse-grained)} that employ the previously defined SA-MKHO operator $\mathcal{S}(\cdot)$. Specifically, the fine-grained branch applies $\mathcal{S}(\cdot)$ on the fine-grained hypergraph $\mathcal{G}^{\mathrm{fin}}$ to capture local rhythmic perturbations and micro-movements using a small temporal window. Simultaneously, the coarse-grained branch applies $\mathcal{S}(\cdot)$ on the coarse-grained hypergraph $\mathcal{G}^{\mathrm{coa}}$ to model stable execution patterns and long-term trends using a larger receptive field. By operating in parallel, these branches enable the model to perceive dynamic variations across different temporal scales within a single module.

{In addition to the fine-grained and coarse-grained structural branches, MPHB includes a Global Temporal Branch (GTB) and a Channel Compression Branch (CCB). GTB applies sliding average pooling to three consecutive temporal positions of the same joint over the full sequence, followed by a linear projection for channel transformation to supplement intra-joint temporal context. CCB applies a linear projection at each temporal--joint position to compress the channel dimension.} The outputs from all four branches are concatenated along the channel dimension. We provide two variants: a residual configuration with skip connection for stable gradient flow, and a direct configuration without residual connection. The block output is denoted as $\mathbf{X}' = \mathcal{M}(\mathbf{X})$.

\begin{figure}[!t]
\centering
\includegraphics[width=\linewidth]{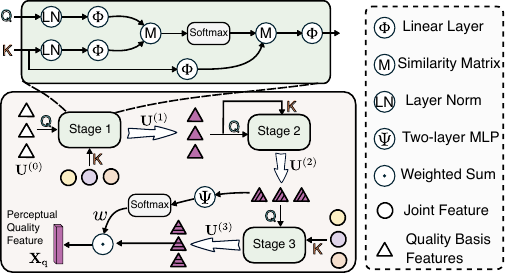}
\caption{{Schematic of the QPM. The module progressively refines learnable scoring bases into quality features via three interactive stages. The attention interaction unit is detailed at the top.}}
\label{fig_QPM}
\end{figure}

\subsubsection{Hierarchical Stacking Architecture}

To capture long-range dependencies efficiently, SHS stacks $L$ layers of MPHB hierarchically. Between consecutive layers, we apply a lightweight temporal downsampling operator $\mathcal{T}_{\ell}(\cdot)$ (e.g., average pooling) to progressively compress temporal resolution and expand the effective receptive field. Given the initial features $\mathbf{X}$, the feature evolution is defined recursively as $\mathbf{X}^{(\ell)} = \mathcal{T}_{\ell}(\mathcal{M}_{\ell} (\mathbf{X}^{(\ell-1)}) )$. In our implementation, we set $L=5$, where the first three layers use the direct MPHB configuration and the last two layers adopt the residual variant for stable gradient flow. The final downsampling operator $\mathcal{T}_5$ performs temporal mean pooling across the entire sequence, producing a compact representation. The final output $\mathbf{X}_{\mathrm{s}} \in \mathbb{R}^{J \times C}$ integrates multi-scale structural information, providing a robust, quality-discriminative representation for the subsequent scoring stage.

\subsection{Quality Perceptive Module (QPM)}

\subsubsection{Motivation and Formulation}
Human judges evaluate actions by attending to specific semantic regions (e.g., body parts, keyframes) rather than processing whole-body information holistically. While the node-level representation \(\mathbf{X}_{s}\) from SHS captures spatio-temporal cues, it lacks the high-level structure of a judge's internal ``action paradigm''. To bridge this gap, we introduce the Quality Perceptive Module (QPM). QPM constructs a set of learnable scoring bases that map local joint features into a structured scoring semantic space. Unlike Xu et al.~\cite{Xu-HumanCentricFineGrainedAction-2025}, our scoring bases act only as aggregation bases for higher-level joint features and do not directly modify the underlying feature space.

As shown in Fig.~\ref{fig_QPM}, QPM is built with stacked attention units. We define the attention operator as $\mathcal{A}(\mathbf{Q}, \mathbf{K})$, where Layer Normalization is applied solely to the Query/Key to preserve the value distribution of the input features. We initialize $N_b$ learnable vectors $\mathbf{U}^{(0)} \in \mathbb{R}^{N_b \times C}$ as Quality Bases. These bases evolve through three stages to mimic the scoring process:

\paragraph{Stage 1 - Semantic Landing}
The scoring bases first query the action features $\mathbf{X}_{s}$ to establish an initial alignment. This step anchors the abstract basis vectors onto the concrete input instance:
\(
\mathbf{U}^{(1)} = \mathcal{A}(\mathbf{U}^{(0)}, \mathbf{X}_{s}){.}
\)

\paragraph{Stage 2 - Intra-basis Structuring}
Scoring dimensions are often coupled (e.g., stability correlates with force). To model these dependencies, we perform self-attention on the scoring bases:
\(
\mathbf{U}^{(2)} = \mathcal{A}(\mathbf{U}^{(1)}, \mathbf{U}^{(1)}){.}
\)
This operation organizes independent vectors into a structured representation space, implicitly capturing the correlations within the scoring criteria system.

\paragraph{Stage 3 - Guided Resampling}
Using the structured bases, we query the action features again to extract fine-grained details relevant to the scoring logic:
\(
\mathbf{U}^{(3)} = \mathcal{A}(\mathbf{U}^{(2)}, \mathbf{X}_{s}).
\)
This step refines the representation by focusing on local execution differences that align with the established scoring directions.

Finally, we compute a dynamic weight vector $\mathbf{w}$ from $\mathbf{U}^{(2)}$ via a two-layer MLP ($\Psi$) and Softmax. The perceptual quality feature is obtained by weighted aggregation:
\begin{equation}
{\mathbf{X}_{q}} = \sum_{k=1}^{N_b} w_k \mathbf{U}^{(3)}_k
\label{eq:qpm_output}
\end{equation}

\subsubsection{Quality Aggregation Loss}
\label{sec:qpm_loss}
To ensure the learned quality bases capture diverse and discriminative semantic factors, we introduce a regularization term $\mathcal{L}_{\mathrm{QPM}} {= \mathcal{L}_{\mathrm{sim}} + \mathcal{L}_{\mathrm{div}}}$ that combines two complementary constraints. Firstly, a diversity constraint on the initial basis set $\mathbf{U}^{(0)}$ penalizes high cosine similarity between basis pairs, where $s_{ij} = \frac{u_i^\top u_j}{\|u_i\| \|u_j\|}$ denotes the cosine similarity and $\tau$ is a similarity threshold:
\begin{equation}
\mathcal{L}_{\mathrm{sim}} = \frac{2}{N_b(N_b-1)} \sum_{i<j} \max(0, s_{ij} - \tau)^2
\label{eq:sim_loss}
\end{equation}

In practice, we employ a threshold-based penalty on cosine distance that applies stronger gradients when bases are nearly identical. Secondly, an attention regulation loss operates on the evolved bases after self-attention:
\begin{equation}
\mathcal{L}_{\mathrm{div}} = \frac{1}{B H N_b} \sum_{b,h,i} R(p_{b,h,i})
\label{eq:div_loss}
\end{equation}
where $p_{b,h,i}$ denotes the attention distribution of basis $i$ at Stage 2 in batch sample $b$ and head $h$. The term $R(\cdot)$ comprises a JSD-based diversity penalty between basis pairs and a peak suppression term to discourage over-concentration, both averaged across batches and heads. Together, these constraints encourage the bases to span distinct quality subspaces while maintaining structured and distributed feature aggregation.

The feature $\mathbf{X}_{q}$ is subsequently fed into a regression MLP to predict the final score. QPM thus transforms low-level spatio-temporal features into a high-level representation consistent with human evaluation logic.

%% file: sec/04-exp.tex
\section{Experiments}
{We conduct experiments on RG, Fis-V, and FS1000, covering overall performance, skeleton spatio-temporal consistency modeling, robustness, and model analysis.}

\subsection{Datasets and Implementation Details}

We conduct extensive experiments on {three long-term AQA benchmarks:} Rhythmic Gymnastics (RG)~\cite{Zeng-HybridDynamicstaticContextaware-2020}, Figure Skating Video (Fis-V)~\cite{Xu-LearningScoreFigure-2020}, {and FS1000~\cite{Xia-SkatingMixerLongTermSport-2023}}.

\textbf{RG Dataset}~\cite{Zeng-HybridDynamicstaticContextaware-2020} contains 1000 videos covering four events: Ball, Clubs, Hoop, and Ribbon (250 videos per event). The videos are recorded at 25 fps with an average duration of 2300 frames ($\sim$1.6 minutes). We follow the standard protocol to use 200 videos for training and 50 for testing. The dataset is characterized by large variance in action duration and rhythmic patterns, evaluating the model's capability on spatio-temporal consistency.

\textbf{Fis-V Dataset}~\cite{Xu-LearningScoreFigure-2020} consists of 500 videos of figure skating short programs. The videos have an average length of $\sim$4500 frames at 25 fps ($\sim$3 minutes). Following the official split, we use 400 videos for training and 100 for testing. The annotations include Technical Element Score (TES) and Program Component Score (PCS). We train separate models for TES and PCS to assess the technical quality and artistic expression, respectively.

{\textbf{FS1000 Dataset}~\cite{Xia-SkatingMixerLongTermSport-2023} is the first audiovisual multimodal dataset for long-term figure skating AQA. It contains 1,000 training videos and 247 validation videos covering eight disciplines: men's, women's, and pairs' short programs and free skating, and ice dance rhythm dance and free dance. Videos are sampled at 25 fps, with approximately 5,000 frames per video. We evaluate seven scores: TES, PCS, Skating Skills (SS), Transitions (TR), Performance (PE), Composition (CO), and Interpretation of Music (IN).}

\subsubsection{Evaluation Metrics}

To comprehensively assess the correlation and numerical consistency between predicted scores and ground-truth scores, we adopt the Spearman’s Rank Correlation Coefficient (SRCC) and two numerical error metrics: Mean Squared Error (MSE) and Range-Normalized $\ell_2$ Error ($R\text{-}\ell_2$).

\input{tabs/rg_srcc}

\paragraph{Spearman’s Rank Correlation Coefficient (SRCC)}
SRCC measures the monotonic relationship between the predicted and ground-truth scores at the ranking level, serving as the most critical metric in AQA. To accommodate tied ranks, we utilize the Pearson correlation on the rank variables:
\begin{equation}
\rho =
\frac{
\sum_{i=1}^{N}(p_i - \bar{p})(q_i - \bar{q})
}{
\sqrt{
\sum_{i=1}^{N}(p_i - \bar{p})^2
\sum_{i=1}^{N}(q_i - \bar{q})^2
}}
\label{eq:srcc}
\end{equation}
where $p_i$ and $q_i$ are the ranks of the predicted and ground-truth scores, respectively, and $\bar{p}, \bar{q}$ denote their means. A higher SRCC value (closer to 1) indicates a stronger alignment between the predicted and true rankings.

\paragraph{Numerical Error Metrics (MSE \& $R\text{-}\ell_2$)}
We employ Mean Squared Error (MSE) to quantify the absolute prediction error in the original score scale. A lower MSE indicates higher numerical accuracy. To further normalize errors across different events with varying score ranges, we adopt the Range-Normalized $\ell_2$ Error ($R\text{-}\ell_2$). It scales the squared error by the ground-truth range:
\begin{equation}
R\text{-}\ell_2
=
100
\times
\frac{
\sum_{i=1}^{N} (\hat{y}_i - y_i)^2
}{
N \cdot (y_{\max} - y_{\min})^2
}
\label{eq:rl2}
\end{equation}
where $\hat{y}_i$ and $y_i$ represent the predicted and ground-truth scores, while $y_{\max}$ and $y_{\min}$ define the ground-truth boundaries.

These metrics provide a holistic view: SRCC focuses on relative ranking consistency, whereas MSE and $R\text{-}\ell_2$ capture absolute numerical precision on raw and normalized scales, respectively.

\subsubsection{Implementation Details}
All experiments are implemented in PyTorch on a single NVIDIA RTX 3090 GPU. In the preprocessing stage, {for RG and Fis-V,} we extract skeletons using OpenPose~\cite{Cao-Openpose-2021} and normalize keypoint coordinates to $[0, 1]$. We strictly use raw OpenPose outputs without interpolation to test robustness. The backbone is an ST-GCN~\cite{Yan-SpatialTemporalGraph-2018} pre-trained on Kinetics-400~\cite{Carreira-QuoVadisAction-2017}, with frozen weights acting solely as a feature extractor. Training utilizes the AdamW optimizer with an initial learning rate of $1\times10^{-3}$, weight decay of $1\times10^{-5}$, batch size 8, and mixed precision (FP16), following a cosine annealing schedule. To enhance robustness, we apply skeleton-level augmentations such as random joint dropping and temporal jittering. Regarding hyperparameters, we tailor the number of clips and initialization bases $N_b$ for each event: for RG events (Ball, Clubs, Hoop, Ribbon), clip counts are set to 40, 170, 120, and 50, with $N_b$ values of 8, 4, 5, and 3, respectively; for Fis-V subtasks (PCS, TES), clip counts are 34 and 60, with $N_b$ set to 3 and 7. Only the PCS task uses 30\% frame overlap, while others use non-overlapping clips. {For FS1000, we extract skeletons using ViTPose~\cite{xu-vitpose-2022}. Methods with official configurations follow their original experimental settings, while the remaining methods use a unified training configuration. The training protocol is kept consistent within each base method. Additional architectural and implementation details, along with ablation settings, are provided in the supplementary material.}

\subsection{Comparison with State-of-the-Art Methods}
{We compare H-SynF with existing single-modality AQA methods on RG and Fis-V.}

\subsubsection{Performance on the RG Dataset}

{The four apparatus events in RG differ in movement rhythm and apparatus handling, placing different demands on limb coordination and postural control during continuous movements. As shown in Table~\ref{tab:rg_srcc}, H-SynF achieves high SRCC across all four events, with an average SRCC of 0.870, exceeding the skeleton-based SSTDT (0.779) by 0.091. Existing skeleton-based methods typically model spatial joint relations and temporal changes separately. For example, MS-GCN extracts skeleton features through graph and temporal convolutions, while SSTDT uses separate spatial and temporal Transformers before fusion. In contrast, H-SynF directly constructs cross-frame, cross-joint spatio-temporal hyperedges within local temporal windows to jointly model changes in joint motion and coordination between body regions, and progressively expands the temporal receptive field through hierarchical stacking. This modeling strategy better matches continuous action execution and changes in local coordination in RG.}

{Compared with RGB methods, H-SynF achieves a higher average SRCC than PHI~\cite{Zhou-PHIBridgingDomain-2025} (0.870 vs. 0.810), together with the lowest average MSE (4.26) and $R\text{-}\ell_2$ (1.55). On Hoop, its SRCC reaches 0.879, compared with 0.804 for CoFInAl~\cite{Zhou-CoFInAlEnhancingAction-2024}. These results indicate that pose changes and body coordination encoded in skeletons can support both action quality ranking and relatively accurate score estimation.}

\subsubsection{Performance on Fis-V Dataset}

\input{tabs/fisv_srcc}

{Fis-V provides TES and PCS scores for the same program, focusing on the difficulty and execution quality of technical elements and the overall performance of the program, respectively. As shown in Table~\ref{tab:fisv_srcc}, H-SynF achieves the highest SRCC on TES (0.758), exceeding PHI~\cite{Zhou-PHIBridgingDomain-2025} (0.726) and CoFInAl~\cite{Zhou-CoFInAlEnhancingAction-2024} (0.716), along with the lowest MSE and $R\text{-}\ell_2$. Technical elements assessed by TES, such as takeoffs, rotations, and landings, involve continuous postural control. Differences in execution are reflected in both joint trajectories and coordination between body parts. H-SynF jointly aggregates cross-frame, cross-joint features within local temporal windows, allowing these motion changes and coordination relations to contribute jointly to quality assessment.}

{The results on PCS show a different pattern. H-SynF achieves an SRCC of 0.825, higher than the skeleton-based SSTDT~\cite{Lei-SkeletalSpatiotemporalDecoupling-2025} (0.779) but lower than PHI and CoFInAl. H-SynF achieves the lowest MSE and $R\text{-}\ell_2$ on PCS, indicating that it estimates absolute score levels well. Its relatively weaker SRCC, however, indicates limitations in fine-grained ranking among samples with similar scores. TES focuses on technical execution, whereas PCS focuses more on the overall performance of the program. Skeleton representations mainly encode body pose, trajectories, and coordination, whereas RGB features also retain visual cues about appearance and performance. This information may help distinguish samples with similar overall performance, while skeleton representations provide more limited coverage of such differences. H-SynF contains only 1.31M parameters, fewer than SSTDT (11.36M) and CoFInAl (9.70M), while maintaining the above prediction performance.}

\input{tabs/fs1000_srcc}

{\subsection{Evaluation of Skeleton Spatio-Temporal Modeling on FS1000}

\subsubsection{Comparison of Skeleton Modeling Settings}

To further validate skeleton spatio-temporal modeling in broader AQA settings, we evaluate five base methods with different input modalities and compare the original model, Transformer, and SHS. Transformer and SHS use the same skeleton input and fusion strategy, differing only in the skeleton spatio-temporal modeling module.

As shown in Table~\ref{tab:fs1000_srcc}, adding skeleton representations improves the average SRCC of all five base methods, indicating that body structure and motion information can complement the representations of the original modalities. For example, the average SRCC of CoFInAl increases from 0.828 in the original setting to 0.872 with the skeleton Transformer. With the same skeleton input and fusion strategy, replacing Transformer with SHS further increases it to 0.886, and this improvement is consistent across all five base methods. Compared with global attention modeling, SHS jointly aggregates cross-frame, cross-joint relations within local temporal windows, allowing body motion and coordination information to contribute more directly to quality representations.

Different scoring targets do not rely on skeleton information to the same extent. SS primarily evaluates the skater's blade control on the ice. Since the human skeleton does not contain blade information, it can only reflect this scoring criterion indirectly through body posture and motion changes. Although SHS improves the SRCC for SS across all five base methods, some error metrics do not improve accordingly. For example, QGVL's SRCC increases from 0.877 to 0.884, while its $R\text{-}\ell_2$ increases slightly. This indicates that skeleton spatio-temporal information can improve motion-related quality ranking, but its description of blade control remains limited by the available input information. In contrast, IN further depends on the correspondence between motion and music. GDLT, CoFInAl, and QGVL do not use audio, whereas MLAVL explicitly models audio and motion and can therefore use music-related information. PAMFN also uses audio, but its staged training strategy may limit joint optimization across modalities for the final scoring objective.
}

\begin{figure}[t]
\centering
\includegraphics[width=1.00\linewidth]{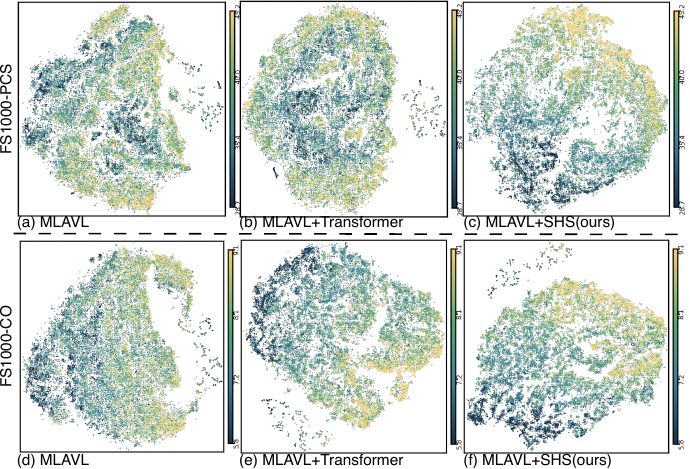}
\caption{{t-SNE visualization of MLAVL clip-level features on FS1000 PCS and CO under the original, skeleton Transformer, and SHS settings. Colors indicate four ground-truth score groups; colorbar values denote their centers.}}
\label{fig:fs1000_feature}
\end{figure}

{\subsubsection{Feature and Prediction Visualization}
To further analyze how different skeleton modeling strategies affect quality representations, we visualize clip-level features for MLAVL on PCS and CO. As shown in Fig.~\ref{fig:fs1000_feature}, adding SHS produces a progression from low to high scores and a more distinct separation between low- and high-score samples, although adjacent score groups still partially overlap. This is consistent with the performance improvements from SHS in Table~\ref{tab:fs1000_srcc}, indicating that local skeleton spatio-temporal relations can further influence the organization of quality-related features. Dimensionality reduction and score grouping settings are provided in the supplementary material.

Fig.~\ref{fig:fs1000_score_scatter} further shows the prediction distributions under different skeleton modeling settings. In the higher-score regions of MLAVL-PCS and GDLT-TES, predictions with SHS are closer to the ground-truth scores, and the corresponding fitted trends are closer to the ideal prediction line. Changes in different metrics are not fully synchronized: for example, QGVL-CO's SRCC increases with SHS, while its $R\text{-}\ell_2$ increases slightly, indicating improved ranking without a corresponding reduction in absolute score error.
}

\begin{figure}[t]
\centering
\includegraphics[width=1.0\linewidth]{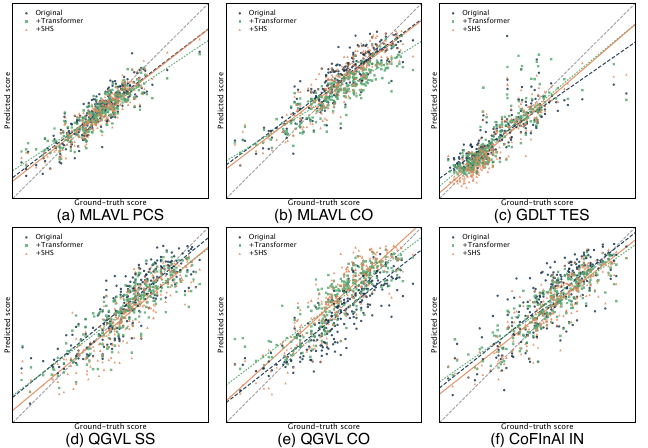}
\caption{{Ground-truth versus predicted scores on six FS1000 method--task combinations under the original, skeleton Transformer, and SHS settings. The gray dashed line denotes $y=x$; colored lines are linear fits for each setting.}}
\label{fig:fs1000_score_scatter}
\end{figure}

\subsection{Ablation Study}
We perform ablation studies on the RG and Fis-V datasets to investigate the effectiveness of our key design choices.

\subsubsection{Analysis of Hypergraph Structure}

\input{tabs/strategy_ablation}

We validate the effectiveness of the Synergetic Hypergraph Stream (SHS) by comparing it with spatio-temporal modeling paradigms in Table~\ref{tab:ablation_shs}. {Full results are in Supplementary Material.}

\paragraph{Necessity of Explicit Modeling} The baseline, devoid of any enhancement module, yields the lowest performance (0.692 RG Avg). Local modeling methods like Decouple-STGCN improve the result to 0.739, but their receptive fields remain limited. While 3D convolution (I3D-STC) extends the temporal range, achieving 0.765, it lacks the flexibility to model non-Euclidean correlations.

Impact of Structural Preservation. Global attention methods (1D/2D-Former) achieve competitive ranking scores (e.g., 0.780 RG Avg for 1D-TVFormer). However, flattening the spatio-temporal structure (1D-TVFormer) destroys local geometric consistency, resulting in instability. This indicates that structure-agnostic global modeling is insufficient for precise AQA regression.

Superiority of Synergetic Design. We first validate the effectiveness of multi-kernel synergetic modeling by replacing the SA-MKHO module with a single fixed hypergraph kernel (HGNN-Single), which still effectively captures structural information and boosts the RG average to 0.801. Our full H-SynF with SA-MKHO further advances this by employing multi-kernel synergetic learning, outperforming HGNN-Single by a margin of 0.069 (0.870 vs. 0.801) on RG and reducing the prediction error on Fis-V significantly. This confirms that the synergetic integration of multi-scale hypergraph kernels is critical for capturing complex, fine-grained action semantics.

\begin{figure}[t]
\centering
\begin{minipage}{0.5\linewidth}
\centering
\includegraphics[width=\linewidth]{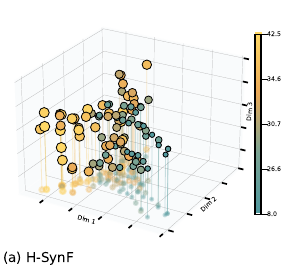}
\end{minipage}%
\hfill
\begin{minipage}{0.5\linewidth}
\centering
\includegraphics[width=\linewidth]{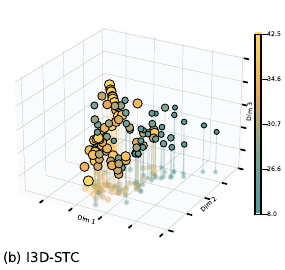}
\end{minipage}
\par\vspace{-0.7mm}
\begin{minipage}{0.5\linewidth}
\centering
\includegraphics[width=\linewidth]{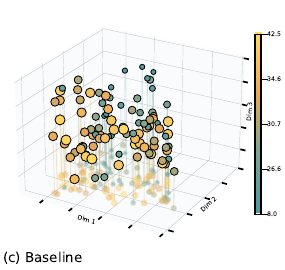}
\end{minipage}%
\hfill
\begin{minipage}{0.5\linewidth}
\centering
\includegraphics[width=\linewidth]{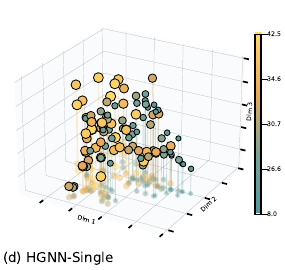}
\end{minipage}
\caption{Feature space visualization using ISOMAP on the Fis-V TES subset for the full model and ablated variants, demonstrating quality separability.}
\label{fig:isomap}
\end{figure}

\begin{figure}[t]
\centering
\includegraphics[width=1\linewidth]{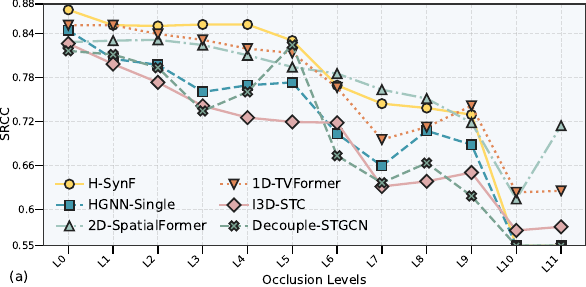}
\par\vspace{0.5mm}
\includegraphics[width=1\linewidth]{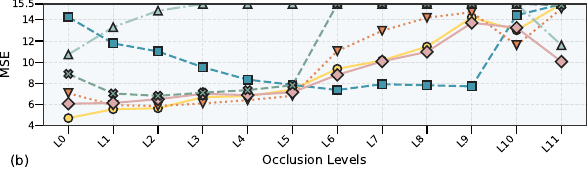}
\caption{Robustness analysis under joint occlusion on the Ribbon event: SRCC (top) and MSE (bottom) under increasing levels of random skeleton keypoint masking during inference.}
\label{fig:robustness}
\end{figure}

\paragraph{Visualization of Feature Manifolds}
To intuitively understand how different modeling paradigms affect the feature space, we visualize the learned representations of test samples from the Fis-V TES subset using ISOMAP. {As shown in Fig.~\ref{fig:isomap}, high- and low-score samples are intermixed in the feature distributions of Baseline and HGNN-Single. The I3D-STC model shows some improvement in the distribution. In contrast, the feature distribution of H-SynF varies more continuously with the ground-truth scores, and high- and low-score samples are more clearly separated. This indicates greater consistency between the learned features and action quality ranking.}

\paragraph{Robustness to Occlusion}

{To analyze how H-SynF responds to missing skeleton keypoints, we progressively increase the level of random keypoint masking on the Ribbon event and compare SRCC and MSE across different modeling paradigms, as shown in Fig.~\ref{fig:robustness}. H-SynF maintains the highest SRCC at L0--L5 but performs slightly below 2D-SpatialFormer at L6, indicating that local spatio-temporal relations can still provide useful quality information when some joints are missing. As occlusion becomes more severe, local skeleton structures are substantially disrupted and H-SynF's performance declines, while global modeling methods exhibit relatively greater stability. These results indicate that H-SynF is relatively robust to mild to moderate keypoint loss but more sensitive to severe disruption of local structure.}

\input{tabs/new_ablation_study}

\subsubsection{Ablation on Multi-scale Hypergraph Components}

\input{tabs/hypergraph_ablation}

We dissect the contributions of each component in our Synergetic Hypergraph Stream by systematically ablating the fine-grained stream, coarse-grained stream, and SA-MKHO module. As shown in Table~\ref{tab:hypergraph_ablation}, we compare the full H-SynF against four variants with different component combinations.

Firstly, removing all hypergraph streams (no components enabled) exhibits the poorest performance, with the SRCC on Ball dropping to 0.603 compared to 0.863 in the full model. This sharp decline confirms that explicit topological modeling via hypergraph streams is fundamental for capturing skeletal joint dependencies.

Secondly, employing only a single granularity stream with SA-MKHO yields suboptimal results. For instance, fine-grained only and coarse-grained only achieve SRCCs of 0.797 and 0.780 on Hoop, respectively, both significantly lower than the full model's 0.879. This indicates that fine-grained local details and coarse-grained global structures are complementary, and their synergetic integration provides more comprehensive spatio-temporal representations.

Finally, the variant without SA-MKHO (retaining both streams but using fixed kernels) suffers from notable performance degradation. Most strikingly, on Ribbon, the regression error $R\text{-}\ell_2$ deteriorates drastically from {1.77} to 5.33. This validates that {SA-MKHO} is crucial for adaptively capturing spatio-temporal dependencies across varying ranges, thereby enhancing the model's adaptability to complex motion patterns.

\subsubsection{Analysis of Quality Perceptive Module (QPM)}

\input{tabs/QPM_ablation}

\begin{figure}[t]
\centering
\begin{minipage}{0.5\linewidth}
\centering
\includegraphics[width=\linewidth]{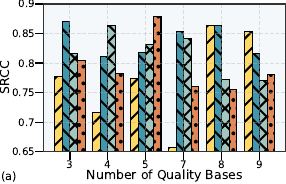}
\end{minipage}%
\hfill
\begin{minipage}{0.5\linewidth}
\centering
\includegraphics[width=\linewidth]{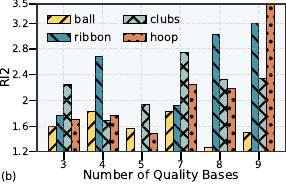}
\end{minipage}
\caption{Sensitivity analysis of the number of quality bases in QPM on the RG dataset: SRCC (left) and $R\text{-}\ell_2$ (right).}
\label{fig:sensitivity_k}
\end{figure}

\begin{figure*}[t]
\centering
\includegraphics[width=1.0\textwidth]{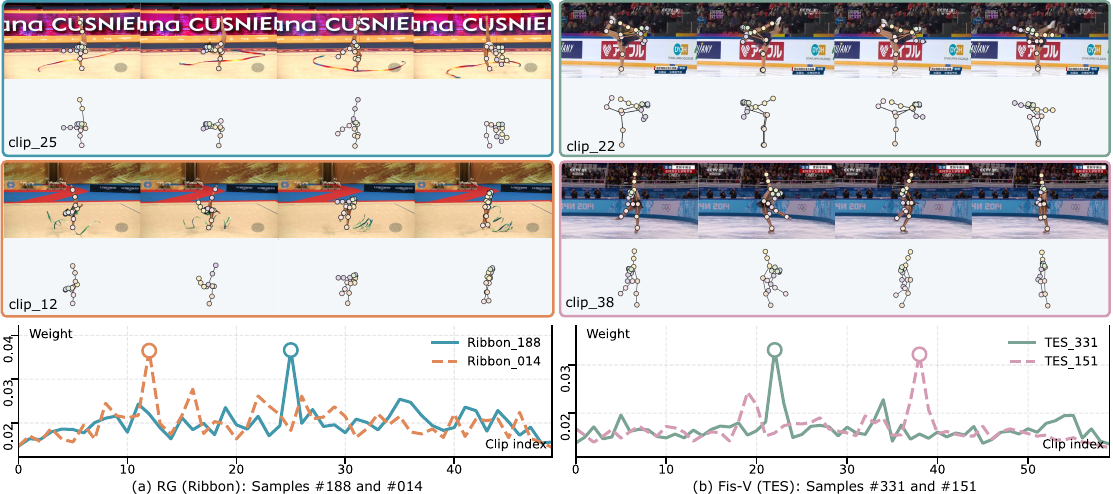}
\caption{{Gradient-based clip attribution for four test samples: (a) RG Ribbon and (b) Fis-V TES. Curves show normalized attribution weights; the highest-weight clip is marked and illustrated with RGB frames and skeletons.}}
\label{fig:fragment_importance}
\end{figure*}

\begin{figure*}[t]
\centering
\includegraphics[width=1.0\textwidth]{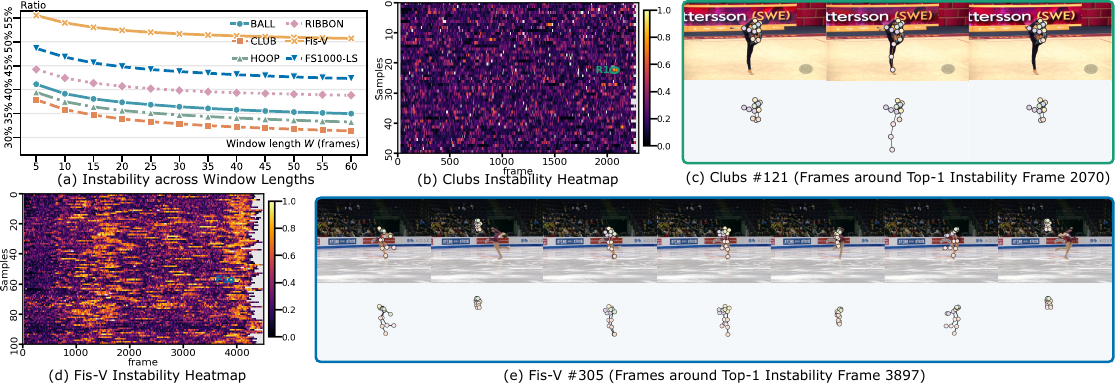}
\caption{{Frame-level skeleton instability analysis across RG, Fis-V, and FS1000-LS. Panel (a) compares the mean anomalous-window ratio over different window lengths. Panels (b)--(e) show the instability distributions and representative frames around the highest-instability locations for Clubs and Fis-V.}}
\label{fig:skeleton_stability}
\end{figure*}

We investigate the design choices within the Quality Perceptive Module (QPM) by evaluating the impact of progressive stage depth and the regularization loss $\mathcal{L}_{\mathrm{QPM}}$. Table~\ref{tab:QPM_ablation} summarizes the results on the RG dataset.

Firstly, we analyze the effect of stage depth by incrementally adding QPM stages. The baseline without any QPM stages achieves moderate performance (Ball SRCC: 0.795). With all three stages enabled, performance improves substantially (Ball SRCC: 0.801, Hoop SRCC: 0.861). This demonstrates that the complete three-stage progression is necessary for constructing a comprehensive quality manifold that captures the full spectrum of action semantics.

Secondly, we examine the contribution of the QPM regularization loss $\mathcal{L}_{\mathrm{QPM}}$. Comparing the variant with all three stages but without $\mathcal{L}_{\mathrm{QPM}}$ to the full model reveals consistent performance gains when the loss is added. For instance, Hoop SRCC improves from 0.861 to 0.879, and Ball regression error decreases from 1.82 to 1.27. This validates that $\mathcal{L}_{\mathrm{QPM}}$ is critical for guiding the learned quality bases to maintain diversity and align effectively with score distributions, thereby enhancing both correlation and regression accuracy.

Finally, we analyze the impact of the number of learnable quality bases in the QPM. Fig.~\ref{fig:sensitivity_k} illustrates the performance variations across different base counts for each RG event.

The optimal base count varies significantly depending on the event type, reflecting the diverse semantic complexity of different sports. For instance, Ribbon achieves peak performance with a smaller base count of 3 (SRCC $\approx$ 0.87), suggesting a more compact semantic space. In contrast, Ball requires a larger basis set, peaking at 8 bases (SRCC $\approx$ 0.86), likely due to the higher complexity and variability of ball-handling techniques. Similarly, Clubs benefits from 4 bases while Hoop performs best with 5 bases. Notably, performance degrades when using too few or too many bases, indicating the importance of matching the quality subspace dimensionality to task complexity. Based on these observations, we adopt event-specific base counts to maximize adaptivity and performance for each subtask.

{\subsubsection{Ablation of Additional Design Choices}

Table~\ref{tab:new_ablation_study} analyzes the MPHB auxiliary branches, Value Layer Normalization (V-LN) in QPM, and coarse-grained hyperedge connection strategies. Removing either GTB or CCB reduces the average SRCC on RG from 0.870 to 0.819, indicating that both auxiliary paths contribute positively to the representation. On Fis-V, removing GTB reduces SRCC to 0.713 and increases MSE to 22.88; removing CCB yields an SRCC of 0.750 and an MSE of 12.93. GTB supplements the temporal context through temporal pooling, while CCB maps channels at each temporal--joint position, providing feature transformations at a different level from hyperedge-based structural aggregation. These results show that the two auxiliary features complement multi-granularity hypergraph representations.

Applying Layer Normalization to Value in QPM further increases prediction errors. On RG, $R\text{-}\ell_2$ increases from 1.55 to 2.11, and on Fis-V, it increases from 1.33 to 2.09; Fis-V MSE also increases from 12.30 to 20.26. These results support the current setting of normalizing only Query and Key: Query/Key normalization regulates attention matching, while retaining unnormalized Value avoids further altering its response distribution before feature aggregation, thereby preserving the original feature responses.

We also analyze the connection density in coarse-grained hyperedges. The full model progressively reduces connection density with temporal distance, retaining richer group-level connections in adjacent frames and using sparser corresponding-joint connections in more distant frames. To evaluate this design, we construct two alternatives: w/o DCC (Dense Coarse Connections) applies the sparse distant-frame rule to adjacent frames, while w/ DCC applies the dense adjacent-frame rule to distant frames. With w/o DCC, average SRCC on RG and Fis-V drops to 0.809 and 0.711, respectively; with w/ DCC, it drops further to 0.793 and 0.651. Both alternatives perform worse than the full model, with a larger decline when distant frames are made denser. Under the current experimental settings, the original design with denser near-neighbor and sparser distant-neighbor connections outperforms both uniform strategies, providing further experimental support for this connection density design.
}

{\subsection{Visualization and Skeleton Stability Analysis}

\subsubsection{Clip Importance}

To examine how H-SynerFlow responds to different local action clips when scoring long sequences, we compute clip-level gradient attribution based on the final predicted score. Fig.~\ref{fig:fragment_importance} shows test samples with low prediction errors from RG Ribbon and Fis-V TES. Attribution computation and normalization details are provided in the supplementary material.

As shown in Fig.~\ref{fig:fragment_importance}, attribution responses vary clearly across temporal positions, with pronounced peaks in some local clips. The figure further shows the RGB frames and corresponding skeletons at the highest-response position of each sample to visualize the corresponding action content. The response peaks occur at different temporal positions across samples, indicating that the final quality prediction is nonuniformly attributed over time and is more strongly associated with certain fine-grained action clips.

\subsubsection{Skeleton Stability}

To further analyze the difference in performance gains of skeleton-only H-SynerFlow between RG and Fis-V, we measure frame-level instability in the raw skeleton sequences in terms of pose changes, body center and scale changes, and transient missing joints. Metric definitions, thresholds, and window settings are provided in the supplementary material.

As shown in Fig.~\ref{fig:skeleton_stability}(a), Fis-V generally has a higher mean anomalous-window ratio than the RG events across the evaluated window lengths. The statistics for the FS1000 women's short program (FS1000-LS) are also reported as an additional reference for the same type of event as Fis-V. For a five-frame window, the anomalous-window ratios are 55.5\% for Fis-V and 48.6\% for FS1000-LS, compared with 37.9\%--44.2\% for the four RG events. Fig.~\ref{fig:skeleton_stability}(b)--(e) further shows representative test samples around the frames with the highest instability responses for Clubs and Fis-V. The anomalies in Clubs mainly involve local missing joints and positional shifts, whereas the high-instability responses in Fis-V are more densely distributed. Some Fis-V frames also exhibit clear subject mismatches, with the estimated skeleton displaced from the target athlete onto a person in the background. Such deviations cause the model to capture information unrelated to the target athlete's action quality. Accordingly, recent AQA methods have adopted different strategies to increase their focus on the performer and quality-relevant regions~\cite{Gedamu-SelfsupervisedSubactionParsing-2024,Zhang-ScaledBackgroundSwap-2025,Moodley-I3DAELSTM2StreamAutoencoder-2025,Han-FineCausalCausalBasedFramework-2025}. These instance-level differences are consistent with the overall statistical trend in Fig.~\ref{fig:skeleton_stability}(a).

Through its core SHS module, H-SynerFlow explicitly models cross-frame, cross-joint spatio-temporal relations within local temporal windows. When skeleton sequences exhibit substantial local fluctuations, cross-frame joint correspondences and local body structure are disrupted, reducing the reliability of the information available for fine-grained spatio-temporal modeling. Therefore, the higher skeleton instability in Fis-V may be one factor behind the smaller performance gains of H-SynerFlow on this dataset than on RG.

}

%% file: tabs/rg_srcc.tex
\setlength{\abovecaptionskip}{1pt}  
\setlength{\belowcaptionskip}{0pt}  
\begin{table*}[t]
    \centering
    \footnotesize
    \renewcommand{\arraystretch}{1.05}  
    \rowcolors{4}{gray!10}{white}
    \setlength{\tabcolsep}{0.5em}
    \caption{  
    Performance comparison with state-of-the-art single-modality methods on the RG dataset.
     {Metrics are SRCC ($\uparrow$), MSE ($\downarrow$), and R-$\ell_2$ ($\downarrow$).}
     {\textbf{Bold} and \underline{underline} indicate the best and second-best results.} {Average SRCC is computed using the Fisher-z transformation.} 
    {$^{*}$ denotes reproduced or recalculated results, and '--' denotes unavailable results.}
    }
    \begin{adjustbox}{max width=\textwidth, scale=1.0} 
        \begin{tabular}{@{}r r *{5}{l l l}@{}} 
            \toprule
            \rowcolor{white} 
            \multirow{2.5}{*}{\bf Venue} &
            \multirow{2.5}{*}{\bf Model} &
            \multicolumn{3}{c}{\bf Ball} &
            \multicolumn{3}{c}{\bf Clubs} &
            \multicolumn{3}{c}{\bf Hoop} &
            \multicolumn{3}{c}{\bf Ribbon} &
            \multicolumn{3}{c}{\bf Average} \\
            \cmidrule(lr){3-5}
            \cmidrule(lr){6-8}
            \cmidrule(lr){9-11}
            \cmidrule(lr){12-14}
            \cmidrule(lr){15-17}
            \rowcolor{white} 
            &&
            \textbf{SRCC} & \textbf{MSE} & \textbf{R-$\ell_2$} &
            \textbf{SRCC} & \textbf{MSE} & \textbf{R-$\ell_2$} &
            \textbf{SRCC} & \textbf{MSE} & \textbf{R-$\ell_2$} &
            \textbf{SRCC} & \textbf{MSE} & \textbf{R-$\ell_2$} &
            \textbf{SRCC} & \textbf{MSE} & \textbf{R-$\ell_2$} \\
            \midrule
            
            \textit{TCSVT'19} & MS-LSTM{$^{*}$}~\cite{Xu-LearningScoreFigure-2020} &
            {0.606} & {7.62} & {2.03} &
            {0.597} & {8.78} & {4.11} &
            {0.625} & {7.56} & {2.84} &
            {0.693} & {9.46} & {3.54} &
            {0.632} & {8.36} & {3.13} \\
            
            \scriptsize{ACM MM'20} & {\scriptsize ACTION-NET}{$^{*}$}~\cite{Zeng-HybridDynamicstaticContextaware-2020} &
            {0.652} & {8.30} & {2.21} &
            {0.726} & {5.93} & {2.78} &
            {0.729} & {5.86} & {2.20} &
            {0.804} & {6.04} & {2.25} &
            {0.732} & {6.53} & {2.36} \\
            
            \textit{ICCV'21} & CoRe{$^{*}$}~\cite{Yu-GroupawareContrastiveRegression-2021} &
            {0.759} & {6.80} & {1.81} &
            {0.757} & {6.10} & {2.86} &
            {0.756} & {5.35} & {2.01} &
            {0.783} & {9.01} & {3.37} &
            {0.764} & {6.82} & {2.51} \\

            {\textit{ECCV'22}} & {TPT$^{*}$~\cite{Bai-ActionQualityAssessment-2022}} &
            {0.479} & {11.48} & {3.06} &
            {0.628} & {9.22} & {4.32} &
            {0.621} & {10.93} & {4.11} &
            {0.701} & {9.33} & {3.49} &
            {0.613} & {10.24} & {3.75} \\

            \textit{CVPR'22} & GDLT{~\cite{Xu-LikertScoringGrade-2022}} &
            0.746 & {5.70$^{*}$} & {1.52$^{*}$} &
            0.802 & \underline{4.10$^{*}$} & \underline{1.92$^{*}$} &
            0.765 & {6.22$^{*}$} & {2.34$^{*}$} &
            0.741 & {6.76$^{*}$} & {2.53$^{*}$} &
            0.765 & {5.70$^{*}$} & {2.08$^{*}$} \\
            
            \textit{AI'23} & MS-GCN~\cite{Lei-MultiskeletonStructuresGraph-2023} &
            0.640 & {9.08$^{*}$} & {2.42$^{*}$} &
            0.790 & {5.41$^{*}$} & {2.53$^{*}$} &
            0.670 & {8.77$^{*}$} & {3.29$^{*}$} &
            0.790 & {8.90$^{*}$} & {3.33$^{*}$} &
            {0.730$^{*}$} & {8.04$^{*}$} & {2.89$^{*}$} \\
            
            \textit{TCSVT'23} & HGCN{$^{*}$}~\cite{Zhou-HierarchicalGraphConvolutional-2023} &
            {0.717} & {6.19} & {1.65} &
            {0.753} & {9.77} & {4.58} &
            {0.751} & {5.44} & {2.04} &
            {0.796} & {6.81} & {2.54} &
            {0.756} & {7.05} & {2.70} \\
            
            \textit{NCAA'24} & DAE{$^{*}$}~\cite{Zhang-AutoencodingScoreDistribution-2024} &
            {0.560} & {8.82} & {2.35} &
            0.742 & {6.11} & {2.86} &
            {0.714} & {7.00} & {2.63} &
            {0.746} & {10.71} & {4.00} &
            {0.697} & {8.16} & {2.96} \\

            \textit{INFS'24} & T\textsuperscript{2}CR{$^{*}$}~\cite{Ke-TwopathTargetawareContrastive-2024} &
            {0.686} & {8.05} & {2.14} &
            {0.650} & {6.82} & {3.19} &
            {0.737} & {7.33} & {2.76} &
            {0.760} & {7.47} & {2.79} &
            {0.711} & {7.42} & {2.72} \\
            
            \textit{IJCAI'24} & CoFInAl~\cite{Zhou-CoFInAlEnhancingAction-2024} &
            0.809 & \underline{5.09$^{*}$} & \underline{1.35$^{*}$} &
            {0.806} & {5.02$^{*}$} & {2.35$^{*}$} &
            {0.804} & {20.81$^{*}$} & {7.83$^{*}$} &
            {0.810} & {7.13$^{*}$} & {2.66$^{*}$} &
            {0.807} & {9.51$^{*}$} & {3.55$^{*}$} \\
            
            \textit{KBS'25} & SSTDT~\cite{Lei-SkeletalSpatiotemporalDecoupling-2025} &
            0.703 & {7.82$^{*}$} & {2.08$^{*}$} &
            0.800 & {9.90$^{*}$} & {4.64$^{*}$} &
            0.761 & {26.93$^{*}$} & {10.13$^{*}$} &
            \underline{0.833} & {17.58$^{*}$} & {6.57$^{*}$} &
            {0.779$^{*}$} & {15.56$^{*}$} & {5.86$^{*}$} \\
            
            \textit{TCSVT'25} & ASGTN~\cite{Liu-AdaptiveSpatiotemporalGraph-2025} &
            0.792 & {7.04$^{*}$} & {1.87$^{*}$} &
            \underline{0.825} & {4.49$^{*}$} & {2.10$^{*}$} &
            0.784 & \underline{5.29$^{*}$} & \underline{1.99$^{*}$} &
            0.793 & \underline{5.88$^{*}$} & \underline{2.19$^{*}$} &
            0.799 & \underline{5.68$^{*}$} & \underline{2.04$^{*}$} \\
            
            \textit{TIP'25} & PHI~\cite{Zhou-PHIBridgingDomain-2025} &
            \underline{0.818} & -- & 2.18 &
            0.803 & -- & 2.14 &
            \underline{0.812} & -- & 2.11 &
            0.805 & -- & 2.74 &
            \underline{0.810} & -- & {2.29$^{*}$} \\

            \arrayrulecolor{gray}\specialrule{.4pt}{2pt}{2pt}\arrayrulecolor{black}
            
            \multicolumn{2}{c}{\bf H-SynF (Ours)} &
            \textbf{0.863} & \textbf{4.76} & \textbf{1.27} & 
            \textbf{0.864} & \textbf{3.61} & \textbf{1.69} & 
            \textbf{0.879} & \textbf{3.95} & \textbf{1.48} & 
            \textbf{0.872} & \textbf{4.73} & \textbf{1.77} & 
            \textbf{0.870} & \textbf{4.26} & \textbf{1.55} \\
            \bottomrule
        \end{tabular}
    \end{adjustbox}
    \label{tab:rg_srcc}
\end{table*}

%% file: tabs/fisv_srcc.tex
\setlength{\abovecaptionskip}{1pt}  
\setlength{\belowcaptionskip}{0pt}   
\begin{table*}[t]
    \centering
    \footnotesize
    \renewcommand{\arraystretch}{1.05}
    \rowcolors{4}{gray!10}{white}
    \setlength{\tabcolsep}{0.5em}
    \caption{
    Performance comparison with state-of-the-art single-modality methods on the FIS-V dataset. 
    The performance is evaluated using SRCC ($\uparrow$), MSE ($\downarrow$), and R-$\ell_2$ ($\downarrow$). 
    \textbf{Bold} and \underline{underline} mark the best and second-best results, respectively. 
    {$^{*}$ denotes reproduced or recalculated results, and '--' denotes unavailable results.}
    }

    \begin{adjustbox}{max width=\textwidth, scale=1.0} 
        \begin{tabular}{@{}r r c c
            @{\hskip 6pt} l l l
            @{\hskip 6pt} l l l
            @{\hskip 6pt} l l l @{}}
            \toprule
            \multirow{2.5}{*}{\bf Venue} &
            \multirow{2.5}{*}{\bf Model} &
            \multirow{2.5}{*}{\bf Modality} &
            \multirow{2.5}{*}{\bf Params(M)} &
            \multicolumn{3}{c}{\textbf{TES}} &
            \multicolumn{3}{c}{\textbf{PCS}} &
            \multicolumn{3}{c}{\textbf{Average}} \\
            \cmidrule(lr){5-7}
            \cmidrule(lr){8-10}
            \cmidrule(lr){11-13}
            \rowcolor{white} 
            & & & &
            \textbf{SRCC} & \textbf{MSE} & \textbf{R-$\ell_2$} &
            \textbf{SRCC} & \textbf{MSE} & \textbf{R-$\ell_2$} &
            \textbf{SRCC} & \textbf{MSE} & \textbf{R-$\ell_2$} \\
            \midrule
            
           \textit{TCSVT'19} & MS-LSTM~\cite{Xu-LearningScoreFigure-2020} & RGB & {2.13} &
            0.650 & 19.91 & -- &
            0.780 & 8.35 & -- &
            0.721$^{*}$ & 14.13$^{*}$ & -- \\
            
            \textit{ACM MM'20} & ACTION-NET{$^{*}$}~\cite{Zeng-HybridDynamicstaticContextaware-2020} & RGB & {3.54} &
            {0.710} & \underline{18.01} & \underline{1.51} &
            {0.791} & {9.29} & {1.48} &
            {0.753} & \underline{13.65} & \underline{1.50} \\
            
            \textit{ICCV'21} & CoRe{$^{*}$}~\cite{Yu-GroupawareContrastiveRegression-2021} & RGB & 2.51 &
            {0.698} & {22.35} & {1.87} &
            {0.818} & {11.36} & {1.81} &
            {0.765} & {16.86} & {1.84} \\
            
            \textit{CVPR'22} & GDLT{~\cite{Xu-LikertScoringGrade-2022}} & RGB & {3.16$^{*}$} &
            {0.685} & {37.71$^{*}$} & {3.16$^{*}$} &
            {0.820} & {23.47$^{*}$} & {3.74$^{*}$} &
            0.761 & {30.59$^{*}$} & {3.45$^{*}$} \\
            
            \textit{ECCV'22} & TPT{$^{*}$}~\cite{Bai-ActionQualityAssessment-2022} & RGB & {5.66} &
            {0.631} & {24.65} & {2.06} &
            {0.801} & \underline{8.24} & \underline{1.31} &
            {0.727} & {16.45} & {1.69} \\
            
            \textit{JVCIR'22} & ST-GCN+~\cite{Li-SkeletonbasedDeepPose-2022} & Skeleton & {120.79$^{*}$} &
            0.670 & 19.78 & {2.09$^{*}$} &
            0.760 & 8.88 & {1.54$^{*}$} &
            {0.718$^{*}$} & 14.33$^{*}$ & {1.82$^{*}$} \\
            
            \textit{TCSVT'23} & HGCN{$^{*}$}~\cite{Zhou-HierarchicalGraphConvolutional-2023} & RGB & {1.28} &
            {0.661} & {21.42} & {1.79} &
            {0.799} & {13.40} & {2.14} &
            {0.738} & {17.41} & {1.97} \\
            
            \textit{ACM MM'23} & LUSD-NET~\cite{Ji-LocalizationassistedUncertaintyScore-2023} & RGB & -- &
            0.679 & -- & -- &
            0.823 & -- & -- &
            0.760 & -- & -- \\

            {\textit{INFS'24}} & {T\textsuperscript{2}CR$^{*}$~\cite{Ke-TwopathTargetawareContrastive-2024}} & {RGB} & {0.62} &
            {0.695} & {23.66} & {1.98} &
            {0.778} & {12.73} & {2.03} &
            {0.739} & {18.20} & {2.01} \\
            
            \textit{NCAA'24} & DAE{$^{*}$}~\cite{Zhang-AutoencodingScoreDistribution-2024} & RGB & {0.30} &
            {0.654} & {22.79} & {1.91} &
            {0.777} & {11.37} & {1.81} &
            {0.721} & {17.08} & {1.86} \\

            \textit{IJCAI'24} & CoFInAl~\cite{Zhou-CoFInAlEnhancingAction-2024} & RGB & {9.70$^{*}$} &
            {0.716} & {34.91$^{*}$} & {2.92$^{*}$} &
            {0.843} & {17.16$^{*}$} & {2.74$^{*}$} &
            {0.788} & {26.04$^{*}$} & {2.83$^{*}$} \\
            
            \textit{KBS'25} & SSTDT~\cite{Lei-SkeletalSpatiotemporalDecoupling-2025} & Skeleton & 11.36 &
            0.595 & {27.97$^{*}$} & {2.34$^{*}$} &
            0.779 & {11.65$^{*}$} & {1.86$^{*}$} &
            0.698$^{*}$ & {19.81$^{*}$} & {2.10$^{*}$} \\
            
            \textit{TCSVT'25} & ASGTN~\cite{Liu-AdaptiveSpatiotemporalGraph-2025} & RGB & {4.28$^{*}$} &
            0.703 & {24.94$^{*}$} & {2.09$^{*}$} &
            \underline{0.845} & {9.91$^{*}$} & {1.58$^{*}$} &
            0.784 & {17.43$^{*}$} & {1.84$^{*}$} \\
            
            \textit{TIP'25} & PHI~\cite{Zhou-PHIBridgingDomain-2025} & RGB & 3.00 &
            \underline{0.726} & -- & 2.54 &
            \textbf{0.867} & -- & 1.65 &
            \textbf{0.808$^{*}$} & -- & {2.10$^{*}$} \\
            
            \arrayrulecolor{gray}\specialrule{.4pt}{2pt}{2pt}\arrayrulecolor{black}
            
            \multicolumn{2}{c}{\bf H-SynF (Ours)} & Skeleton & 1.31 &
            \textbf{0.758} & \textbf{16.63} & \textbf{1.39} & 
            0.825 & \textbf{7.96} & \textbf{1.27} & 
            \underline{0.794} & \textbf{12.30} & \textbf{1.33} \\
            \bottomrule
        \end{tabular}
    \end{adjustbox}
    \label{tab:fisv_srcc}
\end{table*}

%% file: tabs/fs1000_srcc.tex
{
\setlength{\abovecaptionskip}{1pt}
\setlength{\belowcaptionskip}{0pt}
\begin{table*}[t]
    \centering
    \footnotesize
    \newcommand{\fsresult}[2]{#1\,{\tiny #2}}
    \renewcommand{\arraystretch}{1.15}
    \setlength{\tabcolsep}{0.5em}
    \caption{
    Performance comparison of different skeleton modeling settings on the FS1000 dataset.
    Performance is evaluated using SRCC ($\uparrow$) and R-$\ell_2$ ($\downarrow$); average SRCC uses the Fisher-Z transformation, and average R-$\ell_2$ uses the arithmetic mean. Percentages denote relative changes from the original setting (None). $^{*}$ denotes reproduced results.
    }
    \begin{adjustbox}{max width=\textwidth,scale=0.98}
        \begin{tabular}{@{}l | c *{7}{c c} l l@{}}
            \toprule
            \multicolumn{1}{c|}{\multirow{2}{*}[-0.5ex]{\bf Method}} &
            \multicolumn{1}{c}{\textbf{Skeleton}} &
            \multicolumn{2}{c}{\bf TES} &
            \multicolumn{2}{c}{\bf PCS} &
            \multicolumn{2}{c}{\bf SS} &
            \multicolumn{2}{c}{\bf TR} &
            \multicolumn{2}{c}{\bf PE} &
            \multicolumn{2}{c}{\bf CO} &
            \multicolumn{2}{c}{\bf IN} &
            \multicolumn{2}{c}{\bf Average} \\
            \cmidrule(lr){3-4}
            \cmidrule(lr){5-6}
            \cmidrule(lr){7-8}
            \cmidrule(lr){9-10}
            \cmidrule(lr){11-12}
            \cmidrule(lr){13-14}
            \cmidrule(lr){15-16}
            \cmidrule(lr){17-18}
            & \textbf{Modeling} &
            \textbf{SRCC} & \textbf{R-$\ell_2$} &
            \textbf{SRCC} & \textbf{R-$\ell_2$} &
            \textbf{SRCC} & \textbf{R-$\ell_2$} &
            \textbf{SRCC} & \textbf{R-$\ell_2$} &
            \textbf{SRCC} & \textbf{R-$\ell_2$} &
            \textbf{SRCC} & \textbf{R-$\ell_2$} &
            \textbf{SRCC} & \textbf{R-$\ell_2$} &
            \textbf{SRCC} & \textbf{R-$\ell_2$} \\
            \midrule

            \rowcolor{white}

            & None &
            0.869 & 0.89 &
            0.834 & 0.89 &
            0.836 & \underline{1.35} &
            0.820 & 2.03 &
            0.809 & \underline{0.77} &
            0.826 & 2.21 &
            0.814 & \underline{1.53} &
            0.831 & 1.38 \\

            & Transformer &
            \underline{0.882} & \underline{0.84} &
            \underline{0.852} & \underline{0.63} &
            \underline{0.841} & \underline{1.35} &
            \underline{0.841} & \underline{1.16} &
            \underline{0.818} & 0.84 &
            \underline{0.833} & \underline{1.29} &
            \underline{0.815} & 1.57 &
            \fsresult{\underline{0.842}}{$\uparrow$1.32\%} & \fsresult{\underline{1.10}}{$\downarrow$20.29\%} \\

            \rowcolor{gray!10}
            \cellcolor{white}\multirow{-3}{*}{\shortstack[l]{GDLT$^{*}$~\cite{Xu-LikertScoringGrade-2022}\\{\fontsize{6pt}{7pt}\selectfont\textit{CVPR'22}}\\{\fontsize{6pt}{7pt}\selectfont RGB}}} & SHS (Ours) &
            \textbf{0.888} & \textbf{0.62} &
            \textbf{0.879} & \textbf{0.54} &
            \textbf{0.877} & \textbf{0.90} &
            \textbf{0.903} & \textbf{1.03} &
            \textbf{0.853} & \textbf{0.59} &
            \textbf{0.879} & \textbf{0.95} &
            \textbf{0.860} & \textbf{0.93} &
            \fsresult{\textbf{0.878}}{$\uparrow$5.66\%} & \fsresult{\textbf{0.79}}{$\downarrow$42.75\%} \\

            \arrayrulecolor{gray}\specialrule{.4pt}{2pt}{2pt}\arrayrulecolor{black}
            & None &
            0.880 & \underline{0.81} &
            0.813 & \underline{0.85} &
            0.835 & 1.54 &
            0.819 & 1.36 &
            0.806 & 0.82 &
            0.826 & 2.49 &
            0.805 & 1.74 &
            0.828 & 1.37 \\

            & Transformer &
            \underline{0.887} & 0.88 &
            \underline{0.874} & \textbf{0.58} &
            \underline{0.876} & \underline{0.94} &
            \underline{0.879} & \underline{1.00} &
            \underline{0.854} & \underline{0.56} &
            \underline{0.870} & \underline{1.00} &
            \underline{0.864} & \underline{1.08} &
            \fsresult{\underline{0.872}}{$\uparrow$5.31\%} & \fsresult{\underline{0.86}}{$\downarrow$37.23\%} \\

            \rowcolor{gray!10}
            \cellcolor{white}\multirow{-3}{*}{\shortstack[l]{CoFInAl$^{*}$~\cite{Zhou-CoFInAlEnhancingAction-2024}\\{\fontsize{6pt}{7pt}\selectfont\textit{IJCAI'24}}\\{\fontsize{6pt}{7pt}\selectfont RGB}}} & SHS (Ours) &
            \textbf{0.898} & \textbf{0.67} &
            \textbf{0.886} & \textbf{0.58} &
            \textbf{0.897} & \textbf{0.84} &
            \textbf{0.894} & \textbf{0.81} &
            \textbf{0.864} & \textbf{0.54} &
            \textbf{0.887} & \textbf{0.85} &
            \textbf{0.869} & \textbf{0.93} &
            \fsresult{\textbf{0.886}}{$\uparrow$7.00\%} & \fsresult{\textbf{0.75}}{$\downarrow$45.26\%} \\

            \midrule
            \rowcolor{white}

            & None &
            0.871 & 0.87 &
            \underline{0.834} & 0.70 &
            0.822 & 1.32 &
            0.831 & 1.28 &
            0.805 & 0.69 &
            0.819 & \underline{1.17} &
            0.802 & 1.32 &
            0.828 & 1.05 \\

            & Transformer &
            \underline{0.879} & \underline{0.73} &
            0.829 & \underline{0.68} &
            \underline{0.838} & \textbf{1.19} &
            \underline{0.839} & \underline{1.22} &
            \underline{0.815} & \underline{0.66} &
            \underline{0.838} & \textbf{1.06} &
            \underline{0.817} & \underline{1.20} &
            \fsresult{\underline{0.838}}{$\uparrow$1.21\%} & \fsresult{\underline{0.96}}{$\downarrow$8.57\%} \\

            \rowcolor{gray!10}
            \cellcolor{white}\multirow{-3}{*}{\shortstack[l]{PAMFN$^{*}$~\cite{Zeng-MultimodalActionQuality-2024}\\{\fontsize{6pt}{7pt}\selectfont\textit{TIP'24}}\\{\fontsize{6pt}{7pt}\selectfont RGB, Flow, Audio}}} & SHS (Ours) &
            \textbf{0.880} & \textbf{0.66} &
            \textbf{0.844} & \textbf{0.66} &
            \textbf{0.847} & \underline{1.20} &
            \textbf{0.850} & \textbf{1.15} &
            \textbf{0.837} & \textbf{0.63} &
            \textbf{0.842} & 1.21 &
            \textbf{0.837} & \textbf{1.12} &
            \fsresult{\textbf{0.849}}{$\uparrow$2.54\%} & \fsresult{\textbf{0.95}}{$\downarrow$9.52\%} \\

            \arrayrulecolor{gray}\specialrule{.4pt}{2pt}{2pt}\arrayrulecolor{black}
            & None &
            \underline{0.875} & \underline{0.95} &
            \underline{0.874} & 0.72 &
            \underline{0.877} & \textbf{1.01} &
            0.871 & 1.96 &
            0.849 & 0.80 &
            0.867 & \textbf{1.06} &
            \underline{0.857} & 1.58 &
            0.867 & 1.15 \\

            & Transformer &
            \textbf{0.881} & 1.11 &
            0.869 & \underline{0.67} &
            0.869 & \underline{1.03} &
            \underline{0.872} & \underline{1.41} &
            \underline{0.855} & \underline{0.75} &
            \underline{0.872} & \underline{1.25} &
            0.855 & \textbf{0.95} &
            \fsresult{\underline{0.868}}{$\uparrow$0.12\%} & \fsresult{\underline{1.02}}{$\downarrow$11.30\%} \\

            \rowcolor{gray!10}
            \cellcolor{white}\multirow{-3}{*}{\shortstack[l]{QGVL$^{*}$~\cite{Xu-QualityGuidedVisionLanguageLearning-2025}\\{\fontsize{6pt}{7pt}\selectfont\textit{TMM'25}}\\{\fontsize{6pt}{7pt}\selectfont RGB, Text}}} & SHS (Ours) &
            \textbf{0.881} & \textbf{0.79} &
            \textbf{0.888} & \textbf{0.52} &
            \textbf{0.884} & 1.09 &
            \textbf{0.891} & \textbf{1.13} &
            \textbf{0.859} & \textbf{0.64} &
            \textbf{0.880} & 1.33 &
            \textbf{0.869} & \underline{0.97} &
            \fsresult{\textbf{0.879}}{$\uparrow$1.38\%} & \fsresult{\textbf{0.92}}{$\downarrow$20.00\%} \\

            \arrayrulecolor{gray}\specialrule{.4pt}{2pt}{2pt}\arrayrulecolor{black}
            & None &
            \underline{0.908} & \underline{0.58} &
            0.876 & \underline{0.49} &
            0.894 & \textbf{0.85} &
            0.892 & 0.99 &
            0.881 & 0.57 &
            0.889 & \underline{0.83} &
            0.886 & 0.85 &
            0.890 & \underline{0.74} \\

            & Transformer &
            \underline{0.908} & 0.62 &
            \underline{0.887} & 0.52 &
            \underline{0.897} & \underline{0.88} &
            \underline{0.896} & \underline{0.83} &
            \underline{0.885} & \underline{0.50} &
            \underline{0.897} & 1.03 &
            \underline{0.891} & \underline{0.84} &
            \fsresult{\underline{0.895}}{$\uparrow$0.56\%} & \fsresult{0.75}{$\uparrow$1.35\%} \\

            \rowcolor{gray!10}
            \cellcolor{white}\multirow{-3}{*}{\shortstack[l]{MLAVL$^{*}$~\cite{Xu-LanguageGuidedAudioVisualLearning-2025}\\{\fontsize{6pt}{7pt}\selectfont\textit{CVPR'25}}\\{\fontsize{6pt}{7pt}\selectfont RGB, Text, Audio}}} & SHS (Ours) &
            \textbf{0.909} & \textbf{0.47} &
            \textbf{0.906} & \textbf{0.38} &
            \textbf{0.902} & 0.91 &
            \textbf{0.907} & \textbf{0.74} &
            \textbf{0.900} & \textbf{0.46} &
            \textbf{0.900} & \textbf{0.72} &
            \textbf{0.896} & \textbf{0.73} &
            \fsresult{\textbf{0.903}}{$\uparrow$1.46\%} & \fsresult{\textbf{0.63}}{$\downarrow$14.86\%} \\

            \bottomrule
        \end{tabular}
    \end{adjustbox}
    \label{tab:fs1000_srcc}
\end{table*}
}

%% file: tabs/strategy_ablation.tex
\setlength{\abovecaptionskip}{1pt}  
\setlength{\belowcaptionskip}{0pt}   
\begin{table}[t]
    \centering
    \footnotesize
    \renewcommand{\arraystretch}{1.05}
    \setlength{\tabcolsep}{3.4pt}
    \rowcolors{4}{gray!10}{white}

    \caption{Ablation Study on the Spatial-Temporal Consistency Module (SHS) in H-SynF}
    \vspace{0.5pt}

    \begin{adjustbox}{max width=\textwidth,scale=1.1}
    \begin{tabular}{@{}r *{2}{r r}@{}} 
        \toprule
        \multirow{2.5}{*}{\bf Model} &
        \multicolumn{2}{c}{\bf RG Avg} &
        \multicolumn{2}{c}{\bf Fis\text{-}V Avg} \\
        
        \cmidrule(lr){2-3}
        \cmidrule(lr){4-5}
        
        &
        \textbf{SRCC} & \textbf{R-$\ell_2$} &
        \textbf{SRCC} & \textbf{R-$\ell_2$} \\
        \midrule
        Baseline &
        0.692 & 2.84 &
        0.563 & 2.84 \\

        Decouple-STGCN &
        0.739 & 2.75 &
        0.604 & 2.45 \\

        I3D-STC &
        0.765 & \underline{2.27} &
        \underline{0.735} & \underline{1.53} \\
        
        1D-TVFormer &
        0.780 & 3.43 &
        0.601 & 2.25 \\
        
        2D-SpatialFormer &
        0.782 & 2.54 &
        0.612 & 2.64 \\

        HGNN-Single &
        \underline{0.801} & 2.92 &
        0.646 & 1.96 \\

        \arrayrulecolor{gray}\specialrule{.4pt}{1pt}{1pt}\arrayrulecolor{black}

        \bf H-SynF (Ours) &
        \textbf{0.870} & \textbf{1.55} &
        \textbf{0.794} & \textbf{1.33} \\

        \bottomrule
    \end{tabular}
    \end{adjustbox}
    \label{tab:ablation_shs}
\end{table}

%% file: tabs/new_ablation_study.tex
{
\setlength{\abovecaptionskip}{1pt}
\setlength{\belowcaptionskip}{0pt}
\providecommand{\abresult}[2]{\vtop{\hbox{\strut #1}\nointerlineskip\hbox{\tiny #2}}}
\begin{table}[t]
    \centering
    \footnotesize
    \renewcommand{\arraystretch}{1.0}
    \rowcolors{4}{gray!10}{white}
    \setlength{\tabcolsep}{3.0pt}
    \caption{Ablation of auxiliary branches, Value normalization, and coarse-grained connections on RG and Fis-V. Dataset averages; percentages denote changes from the full model.}
    \begin{adjustbox}{width=0.85\columnwidth}
    \begin{tabular}{@{}c *{6}{l}@{}}
        \toprule
        \rowcolor{white}
        \multirow{2.5}{*}{\bf Setting} &
        \multicolumn{2}{c}{\bf SRCC} &
        \multicolumn{2}{c}{\bf MSE} &
        \multicolumn{2}{c}{\bf R-$\ell_2$} \\
        \cmidrule(lr){2-3}
        \cmidrule(lr){4-5}
        \cmidrule(lr){6-7}
        \rowcolor{white}
        & \textbf{RG} & \textbf{Fis\text{-}V} &
        \textbf{RG} & \textbf{Fis\text{-}V} &
        \textbf{RG} & \textbf{Fis\text{-}V} \\
        \midrule

        \rowcolor{white}
        \multicolumn{1}{c}{\multirow{1}{*}[-0.5ex]{\bf Full model}} &
        0.870 & 0.794 &
        4.26 & 12.30 &
        1.55 & 1.33 \\

        \arrayrulecolor{gray}\specialrule{.4pt}{1pt}{1pt}\arrayrulecolor{black}


        \rowcolor{gray!10}
        \multirow{1}{*}[-0.5ex]{w/o GTB} &
        \abresult{0.819}{$\downarrow$5.86\%} & \abresult{0.713}{$\downarrow$10.20\%} &
        \abresult{7.05}{$\uparrow$65.49\%} & \abresult{22.88}{$\uparrow$86.02\%} &
        \abresult{2.67}{$\uparrow$72.26\%} & \abresult{2.31}{$\uparrow$73.68\%} \\
        \addlinespace[1.5pt]

        \rowcolor{white}
        \multirow{1}{*}[-0.5ex]{w/o CCB} &
        \abresult{0.819}{$\downarrow$5.86\%} & \abresult{0.750}{$\downarrow$5.54\%} &
        \abresult{7.13}{$\uparrow$67.37\%} & \abresult{12.93}{$\uparrow$5.12\%} &
        \abresult{2.58}{$\uparrow$66.45\%} & \abresult{1.40}{$\uparrow$5.26\%} \\
        \addlinespace[1.5pt]

        \rowcolor{gray!10}
        \multirow{1}{*}[-0.5ex]{w/ V-LN} &
        \abresult{0.792}{$\downarrow$8.97\%} & \abresult{0.743}{$\downarrow$6.42\%} &
        \abresult{5.65}{$\uparrow$32.63\%} & \abresult{20.26}{$\uparrow$64.72\%} &
        \abresult{2.11}{$\uparrow$36.13\%} & \abresult{2.09}{$\uparrow$57.14\%} \\
        \addlinespace[1.5pt]

        \rowcolor{white}
        \multirow{1}{*}[-0.5ex]{w/o DCC} &
        \abresult{0.809}{$\downarrow$7.01\%} & \abresult{0.711}{$\downarrow$10.45\%} &
        \abresult{5.99}{$\uparrow$40.61\%} & \abresult{14.98}{$\uparrow$21.79\%} &
        \abresult{2.16}{$\uparrow$39.35\%} & \abresult{1.63}{$\uparrow$22.56\%} \\
        \addlinespace[1.5pt]

        \rowcolor{gray!10}
        \multirow{1}{*}[-0.5ex]{w/ DCC} &
        \abresult{0.793}{$\downarrow$8.85\%} & \abresult{0.651}{$\downarrow$18.01\%} &
        \abresult{7.15}{$\uparrow$67.84\%} & \abresult{16.88}{$\uparrow$37.24\%} &
        \abresult{2.61}{$\uparrow$68.39\%} & \abresult{1.77}{$\uparrow$33.08\%} \\

        \bottomrule
    \end{tabular}
    \end{adjustbox}
    \label{tab:new_ablation_study}
\end{table}
}

%% file: tabs/hypergraph_ablation.tex
\begin{table}[t]
    \centering
    \footnotesize
    \renewcommand{\arraystretch}{1.05}
    \setlength{\tabcolsep}{3.4pt}
    \rowcolors{5}{gray!10}{white}
    \caption{Ablation Study: Impact of Multi-scale Hypergraph Components on the RG Dataset. Fin: fine-grained, Coa: coarse-grained, SA: SA-MKHO.}

    \vspace{1pt}

    \begin{adjustbox}{max width=\columnwidth}
    \begin{tabular}{@{}
        c c c 
        *{4}{r r}
        @{}} 
        \toprule
        \multicolumn{3}{c}{\bf Components} &
        \multicolumn{2}{c}{\bf Ball} &
        \multicolumn{2}{c}{\bf Clubs} &
        \multicolumn{2}{c}{\bf Hoop} &
        \multicolumn{2}{c}{\bf Ribbon} \\
        
        \cmidrule(lr){1-3}
        \cmidrule(lr){4-5}
        \cmidrule(lr){6-7}
        \cmidrule(lr){8-9}
        \cmidrule(lr){10-11}
        
        \textbf{Fin} & \textbf{Coa} & \textbf{SA} &
        \textbf{SRCC} & \textbf{R-$\ell_2$} &
        \textbf{SRCC} & \textbf{R-$\ell_2$} &
        \textbf{SRCC} & \textbf{R-$\ell_2$} &
        \textbf{SRCC} & \textbf{R-$\ell_2$} \\
        \midrule

        & & &
        0.603 & 2.26 &
        0.677 & 2.90 &
        0.683 & 3.92 &
        0.721 & 3.37 \\
        
        \checkmark & & \checkmark &
        0.703 & 1.90 &
        0.776 & 4.87 &
        0.797 & 1.80 &
        0.811 & 2.75 \\
        
        & \checkmark & \checkmark &
        0.710 & 2.03 &
        0.753 & 2.95 &
        0.780 & 1.73 &
        0.755 & 2.13 \\
        
        \checkmark & \checkmark & &
        0.685 & 1.71 &
        0.826 & 2.44 &
        0.821 & 2.19 &
        0.844 & 5.33 \\

        \checkmark & \checkmark & \checkmark &
         \textbf{0.863} &  \textbf{1.27} &
         \textbf{0.864} &  \textbf{1.69} &
         \textbf{0.879} &  \textbf{1.48} &
         \textbf{0.872} &  \textbf{1.77} \\

        \bottomrule
    \end{tabular}
    \end{adjustbox}
    \label{tab:hypergraph_ablation}
\end{table}

%% file: tabs/QPM_ablation.tex
\begin{table}[t]
    \centering
    \footnotesize
    \renewcommand{\arraystretch}{1.05}
    \setlength{\tabcolsep}{3.0pt} 
    \rowcolors{5}{gray!10}{white}

    \caption{Ablation Study of the QPM on the RG Dataset. S1, S2, S3 denote Stage 1, Stage 2, and Stage 3; $\mathcal{L}_q$ denotes $\mathcal{L}_{\mathrm{QPM}}$.}

    \vspace{1pt}

    \begin{adjustbox}{max width=\columnwidth}
    \begin{tabular}{@{}
        c c c c
        *{4}{r r}
        @{}} 
        \toprule
        \multicolumn{4}{c}{\bf QPM} &
        \multicolumn{2}{c}{\bf Ball} &
        \multicolumn{2}{c}{\bf Clubs} &
        \multicolumn{2}{c}{\bf Hoop} &
        \multicolumn{2}{c}{\bf Ribbon} \\
        
        \cmidrule(lr){1-4}
        \cmidrule(lr){5-6}
        \cmidrule(lr){7-8}
        \cmidrule(lr){9-10}
        \cmidrule(lr){11-12}
        
        \textbf{S1} & \textbf{S2} & \textbf{S3} & $\mathcal{L}_q$ &
        \textbf{SRCC} & \textbf{R-$\ell_2$} &
        \textbf{SRCC} & \textbf{R-$\ell_2$} &
        \textbf{SRCC} & \textbf{R-$\ell_2$} &
        \textbf{SRCC} & \textbf{R-$\ell_2$} \\
        \midrule

        & & & &
        0.795 & 1.40 &
        0.792 & 2.37 &
        0.791 & 1.89 &
        0.834 & 2.65 \\

        \checkmark & & & &
        0.791 & 1.60 &
        0.785 & 2.51 &
        0.756 & 2.05 &
        0.798 & 2.53 \\

        \checkmark & \checkmark & & &
        0.769 & 3.81 &
        0.740 & 2.70 &
        0.765 & 2.45 &
        0.868 & \textbf{1.69} \\

        \checkmark & \checkmark & \checkmark & &
        0.801 & 1.82 &
        0.831 & 2.18 &
        0.861 & 1.73 &
        0.843 & 2.54 \\

        \checkmark & \checkmark & \checkmark & \checkmark &
         \textbf{0.863} &  \textbf{1.27} &
         \textbf{0.864} &  \textbf{1.69} &
         \textbf{0.879} &  \textbf{1.48} &
         \textbf{0.872} &  {1.77} \\

        \bottomrule
    \end{tabular}
    \end{adjustbox}
    \label{tab:QPM_ablation}
\end{table}

%% file: sec/05-conclusion.tex
\section{Conclusion}

This paper presents H-SynerFlow, a unified spatio-temporal hypergraph framework for long video action quality assessment. Our key finding is that \textit{local fine-grained spatio-temporal consistency is critical for long-term AQA}. While global temporal modeling captures long-range dependencies, quality assessment relies on subtle coordination patterns within local temporal windows, such as joint synchronization and rhythmic coherence during critical execution phases.

Prior work has explored local modeling via temporal convolutions. We further investigate hypergraph structures for this purpose. Through multi-granular hyperedge construction, H-SynerFlow explicitly models high-order dependencies across frames and joints within critical time windows. On the RG dataset, our method achieves state-of-the-art performance with a Spearman's correlation of 0.870, demonstrating consistent improvements across all apparatus events. {On Fis-V, we achieve the highest TES SRCC among single-modality methods while maintaining competitive performance on PCS. The relatively weaker ranking performance on PCS may reflect the limited coverage of performance information in skeleton representations. On FS1000, integrating SHS into five different AQA methods yields a higher average SRCC in every case. This further validates the effectiveness of local spatio-temporal consistency modeling across methods and modality settings. The skeleton stability analysis shows that Fis-V has more missing joints, localization errors, and skeleton fluctuations. These factors may make local spatio-temporal relation modeling more difficult. Therefore, maintaining stable cross-frame and cross-joint relation modeling under incomplete or unstable skeletons is an important direction for future work.}

Limitations. The current approach has two additional limitations. Firstly, hypergraph construction and convolution incur high computational costs. Building and maintaining hyperedge topology for each temporal window is less efficient than Transformer's one-pass global attention. Secondly, not all temporal segments require fine-grained modeling. In figure skating, gliding transitions (position adjustment, speed preparation) have minimal impact on scoring and only need coarse-grained modeling. Key execution phases {(take-off, mid-air rotation, and landing stability)} determine quality scores and demand fine-grained local modeling. Similarly, in rhythmic gymnastics, apparatus handling and rotational control are more critical than simple movements.

Future directions. We believe combining local fine-grained modeling with global understanding is promising. Adaptive mechanisms could identify key segments for hypergraph-based modeling while using efficient global modeling elsewhere, reducing computational overhead while maintaining performance. Moreover, enhancing robustness to pose estimation errors in high-speed scenarios {through temporal smoothing, multi-frame refinement, or robust feature aggregation} deserves further investigation. Incorporating domain knowledge or multi-modal information (audio, text) to enhance quality representations also merits exploration.

H-SynerFlow provides an effective solution for long-term action quality assessment through explicit local spatio-temporal consistency modeling. We hope this work will benefit future research in long-term AQA.